\documentclass[11pt]{article}

\usepackage[preprint]{acl}

\usepackage{times}
\usepackage{latexsym}
\usepackage{amsmath}
\usepackage{amssymb}
\usepackage{booktabs}       
\usepackage{multirow}       
\usepackage[table]{xcolor}  
\usepackage{algorithm}
\usepackage{algpseudocode}
\usepackage{ragged2e}
\usepackage{enumitem}

\usepackage[T1]{fontenc}

\usepackage[utf8]{inputenc}

\usepackage{microtype}

\usepackage{inconsolata}

\usepackage{graphicx}

\title{Beyond Corrective Content: Social Hypergraphs for Misinformation Intervention}

\author{First Author \\
  Affiliation / Address line 1 \\
  Affiliation / Address line 2 \\
  Affiliation / Address line 3 \\
  \texttt{email@domain} \\\And
  Second Author \\
  Affiliation / Address line 1 \\
  Affiliation / Address line 2 \\
  Affiliation / Address line 3 \\
  \texttt{email@domain} \\}

\author{
  \textbf{Xiaoming Wu}\textsuperscript{1,3},
  \textbf{Yeqing Teng}\textsuperscript{1,3},
  \textbf{Baoshui Jin}\textsuperscript{1,3},
  \textbf{Jinquan Cai}\textsuperscript{1,3},
  \textbf{Libo Qin}\textsuperscript{5},
  \\
  \textbf{Rui Wang}\textsuperscript{6},
  \textbf{Linhai Zhang}\textsuperscript{4},
  \textbf{Weiyu Zhang}\textsuperscript{1,3},
  \textbf{Wenpeng Lu}\textsuperscript{1,3},
  \\
  \textbf{Deyu Zhou}\textsuperscript{2},
  \textbf{Jiasheng Si}\textsuperscript{1,3*}
  \\[0.3em]
  \textsuperscript{1}Key Laboratory of Computing Power Network and Information Security, Ministry of Education, \\
  Shandong Computer Science Center (National Supercomputer Center in Jinan), \\
  Qilu University of Technology (Shandong Academy of Sciences), Jinan, China \\
  \textsuperscript{2}School of Computer Science and Engineering, Southeast University, China \\
  \textsuperscript{3}Shandong Provincial Key Laboratory of Computing Power Internet and Service Computing, \\
  Shandong Fundamental Research Center for Computer Science, Jinan, China \\
  \textsuperscript{4}King's College London, UK \\
  \textsuperscript{5}School of Computer Science and Technology, \\
  Harbin Institute of Technology (Shenzhen), Shenzhen, 518055, China \\
  \textsuperscript{6}School of Computer Science, Nanjing University of Posts and Telecommunications, \\
  Nanjing, 210000, China
}

\begin{document}
\maketitle
{\let\thefootnote\relax\footnotetext{$^*$ Corresponding author (jiashengsi@qlu.edu.cn).}}

\begin{abstract}
By the time misinformation is detected, users may already believe, discuss, or spread it. 
Post-exposure intervention therefore requires deciding which audiences to target, what corrections to deliver, and how to adapt as their responses evolve. 
While existing methods tackle this by tailoring persuasive arguments to individuals or broadcasting fact-checks, both remain content-centered rather than utilizing evolving social feedback to guide intervention.
We address this limitation by formulating \textit{socially driven post-exposure intervention}, where observable social signals within local social groups guide where and how to intervene over time.
To anchor evolving social feedback to actionable intervention scopes, we represent local social groups as hyperedges in a social hypergraph, capturing within-group dynamics while preserving users shared across groups. 
Building on this representation, we instantiate a closed-loop LLM-agent simulation where an external Intervention Agent identifies risk hyperedges from observable stances, generates evidence-grounded group corrections, coordinates messages for shared users, and leverages prior intervention outcomes to refine later rounds. Across four misinformation datasets, our framework achieves the lowest simulated $\mathrm{Trust}_{D7}$ among all compared methods, reducing it by 56--58\% relative to no intervention. It also reduces $\mathrm{SpreadRate}_{D7}$ by 49--84\%.
\end{abstract}

\section{Introduction}
\label{sec:introduction}

Misinformation poses a persistent societal challenge to human cognition and collective behavior due to its widespread and misleading nature \citep{vosoughi2018spread,chen2024combating}.
Computational research has made substantial progress in detecting false or misleading content \citep{zhou2020survey,yang2025rethink}, but detection addresses what is false rather than how to mitigate its cognitive and behavioral effects after users have encountered it.
This motivates \textit{post-exposure intervention}  \citep{hartwig2024landscape,liu2025proactive}, which needs to decide which users or audiences require attention \citep{sakiyama2024efficient}, what corrective information to deliver, and how that response should adapt as beliefs and discussions evolve.
This task is especially difficult because misinformation can continue to influence people's thinking even after they receive and accept a correction, a phenomenon known as the \textit{continued influence effect} \citep{ecker2022psychological}.

Recent post-exposure interventions follow two prominent routes: LLM-based persuasive dialogue \citep{pang2026murse,han2026ed2d}, tailoring corrections to individuals across interactions, and broadcast fact-checking \citep{drolsbach2024community,chuai2024rollout}, disseminating standardized debunkings to broad audiences. Despite operating at different scales, both remain content-centered \citep{zhou2020survey,yang2025rethink}: the former crafts persuasive arguments for isolated individuals while overlooking peer discourse, whereas the latter leverages social factors to disseminate corrections, but fails to adapt their content to evolving group reactions. Consequently, neither leverages evolving social responses to adjust target audiences or corrective strategies, raising a central question: \textbf{how can an intervention policy use evolving social signals to decide where and how to intervene over time?}

We answer this question by proposing \textit{socially driven post-exposure intervention}. In this paradigm, evolving social feedback explicitly guides target selection, strategy formulation, and intervention delivery, rather than merely treating it as a passive factor. Operationalizing this paradigm requires a social scope capable of both capturing evolving group reactions and delivering targeted interventions. To this end, drawing on social science research \citep{mcpherson2001birds}, we introduce \textbf{local social groups} as mesoscopic observation-and-action units, bridging isolated individuals and broad public audiences. Within each group, peer interactions shape how members interpret and act upon misinformation to produce observable social signals, while shared membership defines a coherent target audience for tailored correction. Thus, local social groups anchor evolving collective reactions to actionable intervention scopes.

Formalizing these local social groups requires capturing their complex structural affiliations. Driven by homophily and multiple social identities \citep{cinelli2021echo,turner1987rediscovering}, groups frequently overlap and nest, which traditional pairwise graphs fail to preserve. Drawing on higher-order network research \citep{arruda2024higherorder}, we represent the social environment as a \textbf{social hypergraph}, with users as nodes and local groups as hyperedges. This formalization supports our paradigm along two dimensions. Internally, each hyperedge encapsulates a group's collective reactions to inform tailored strategy formulation. Structurally, hyperedge intersections expose overlaps across groups. This enables precise intervention scoping and coordinated delivery without sending conflicting messages to shared members.

Building on this representation, we instantiate our framework through LLM agent-based social simulation \citep{gao2024llmagent,aher2023simulate}, integrating three coupled components:
(i)~\textbf{Social Hypergraph Environment} constructs local-group hyperedges from users' spatial, social-identity, and psychological similarities; a Controller regulates information routing and visibility across hyperedges, while user agents integrate their profiles, Individual Memory, and Social Memory through a BDI--SIR decision process to update judgments and propagation actions;
(ii)~\textbf{Socially Driven Group-Level Intervention} employs an external Intervention Agent to identify risk hyperedges from observable comments and stance labels, generate evidence-grounded corrections adapted to group profiles and current discourse, coordinate delivery across nested or overlapping hyperedges, and maintain a Correction History to guide subsequent rounds; and
(iii)~\textbf{Social Intervention Measurement} tracks dynamic intervention outcomes across activated users from both cognitive (\textit{Trust}) and behavioral (\textit{SpreadRate}) perspectives. 
Together, these components form a closed loop linking social propagation, group-level intervention, and temporal evaluation.

Evaluated across four misinformation datasets, our framework consistently mitigates both persistent belief (\textit{Trust}) and propagation (\textit{SpreadRate}) compared to content-centered baselines, demonstrating the effectiveness of leveraging evolving group feedback for post-exposure intervention.

\section{Related Work}
\label{sec:related-work}

\noindent \textbf{Post-Exposure Misinformation Intervention}
Existing content-centered interventions \citep{liu2025proactive,yang2025rethink,vithanage2026social} follow two primary routes. (i) LLM-based dialogue tailors corrections to individuals \citep{costello2024durably,salvi2025conversational,pang2026murse} but remains confined to isolated one-on-one interactions, overlooking group influence. (ii) Broadcast-style fact-checking reaches broader audiences \citep{drolsbach2024community,chuai2024rollout,vanderlinden2026prebunking} without adapting to local group traits or group-level social feedback. We address this gap by jointly leveraging social feedback and group features to guide target selection and strategy adaptation.

\begin{figure*}[t]
    \centering
    \includegraphics[width=0.9\textwidth]{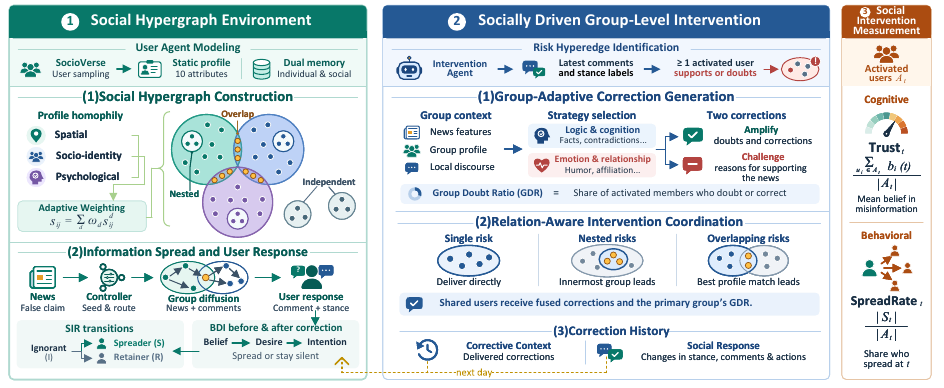}
    \caption{Overview of social hypergraph framework for post-exposure misinformation intervention, integrating the Social Hypergraph Environment, Socially Driven Group-Level Intervention, and Social Intervention Measurement.}
    \label{main}
\end{figure*}

\noindent \textbf{Hypergraphs for Social Group Modeling}
Unlike pairwise graphs, hypergraphs represent users as nodes and local groups as hyperedges, explicitly capturing within-group interactions and overlapping or nested structures \citep{kim2024higherorder,oliveira2026rumor}. Existing studies treat hypergraphs merely as a passive substrate for modeling diffusion and opinion dynamics \citep{yin2026competitive,duan2026opinion,xue2026opinion}. In contrast, we operationalize hyperedges as actionable intervention units and leverage their topology to coordinate cross-group corrections.


\section{Methodology}
\label{sec:methodology}
\subsection{Problem Formulation}
\label{sec:problem-formulation}
To study post-exposure misinformation intervention in an evolving social environment, we design a framework with three properties:
(i) \textbf{socially grounded}: intervention decisions should respond to observable user judgments within local social groups;
(ii) \textbf{group-adaptive}: corrections should remain grounded in factual evidence while adapting to group traits and current discourse; and
(iii) \textbf{relation- and feedback-aware}: corrections should be coordinated for users shared across groups, while intervention outcomes should inform subsequent updates.
We instantiate these properties via a social hypergraph (Figure~\ref{main}; Appendix~\ref{app:workflow}) to mitigate persistent misinformation belief and propagation.

\subsection{Social Hypergraph Environment}
\subsubsection{User Agent Modeling}
Users in a shared social environment may interpret the same information differently due to personal traits and social experiences. We therefore represent each user agent $u_i$ with a static profile $P_i$ (encoding persistent personal attributes) and a dynamic memory $M_i(t)$ (recording decision history and social context).

\paragraph{Profile.}
We instantiate user agents via constrained sampling from the SocioVerse \citep{zhang2025socioverse} pool to preserve demographic proportions (e.g., balanced gender distribution) and ensure category coverage (e.g., diverse Big Five). Each user $u_i$ is assigned a ten-attribute profile $P_i$: \textit{area}, \textit{job}, \textit{education}, \textit{marital}, \textit{race}, \textit{gender}, \textit{age}, \textit{ideology}, \textit{Big Five}, and \textit{religion}. These attributes shape users' information interpretation and social engagement while informing homophily-based hypergraph construction.

\paragraph{Memory.}
Given that each user's judgments depend on both (i) their own opinions and (ii) opinions encountered through social interaction \citep{ecker2022psychological,chuang2024opinion}, each user $u_i$ maintains a dual-component memory $M_i(t)=\bigl(M_i^{\mathrm{ind}}(t),M_i^{\mathrm{soc}}(t)\bigr)$.
The \textbf{individual memory} $M_i^{\mathrm{ind}}(t)$ records $u_i$'s historical judgments about misinformation up to time $t$, each comprising a \textit{comment} $c_i(t)$, a \textit{stance label} $\ell_i(t)\in\{\text{support},\text{doubt},\text{correct}\}$ (corresponding to $c_i(t)$), and a \textit{belief state} $b_i(t)\in[0,1]$. Here, $c_i(t)$ expresses the user's opinion on veracity, $\ell_i(t)$ categorizes this assessment, and $b_i(t)$ quantifies trust in the misinformation.
The \textbf{social memory} $M_i^{\mathrm{soc}}(t)$ stores a profile-conditioned summary of the public comments delivered to $u_i$ at time $t$ via affiliated hyperedges. 
This separation preserves each user's evolving judgment while capturing the local discourse that informs subsequent decisions.

\subsubsection{Social Hypergraph Construction}
Guided by homophily theory \citep{mcpherson2001birds}, which suggests that individuals cluster around shared locations, identities, and psychological traits across intersecting social circles, we model the environment as a social hypergraph $\mathcal{H}=(\mathcal{U},\mathcal{E})$. Here, $\mathcal{U}=\{u_{i}\}_{i=1}^{N}$ is the user set and $\mathcal{E}=\{e_{m}\}_{m=1}^{M}$ is the hyperedge set, where each hyperedge represents a local group and users may belong to multiple hyperedges. 
Given the scarcity of profile-rich group membership data under privacy constraints, we approximate group affinity via profile homophily across three dimensions $d\in\mathcal{D}=\{\mathrm{spa},\mathrm{id},\mathrm{psy}\}$: \textit{spatial} (area), \textit{socio-identity} (education, job, marital, race, gender and age), and \textit{psychological} (ideology, Big Five and religion). For each pair $(u_{i},u_{j})$, we average constituent attribute similarities into $s_{ij}^{d}$ and compute overall similarity $s_{ij}=\sum_{d\in\mathcal{D}}\omega_{d}s_{ij}^{d}$, where global weights $\omega_{d}$ are adaptively derived from each dimension's pairwise similarity variance to favor discriminative dimensions without manual bias (Appendix~\ref{app:homophily}).

Based on the pairwise similarities $s_{ij}$, we construct hyperedges via a homophily-guided procedure (Appendix~\ref{app:homophily}) to mirror real-world social ecosystems of isolated circles, cross-group bridges, and embedded subgroups \citep{turner1987rediscovering,palla2005overlapping}, explicitly inducing three relations:
\begin{itemize}
    \item \textbf{Overlapping:} We first select well-separated representative centers based on $s_{ij}$ to span distinct social circles and form disjoint homophilous groups around each center by similarity. For each pair of groups, we then induce overlapping relations by adding unassigned users with the highest mean similarity to both centers as shared users.
    \item \textbf{Nested:} Within each overlapping hyperedge, we select a subset of exclusive (non-shared) members with the highest mutual similarity $s_{ij}$, forming a cohesive subgroup strictly nested within its parent hyperedge.
    \item \textbf{Independent:} For the remaining unassigned users, we induce independent relations by applying the same center-selection approach used for overlapping hyperedges to form disjoint hyperedges based on $s_{ij}$.
\end{itemize}
Accordingly, any two hyperedges $e_p$ and $e_q$ satisfy one of three structural relations:
\begin{equation}
\small
\operatorname{rel}(e_p,e_q)=
\begin{cases}
\mathrm{ind.},
& e_p\cap e_q=\varnothing,\\
\mathrm{overlap.},
& e_p\cap e_q\notin\{\varnothing,e_p,e_q\},\\
\mathrm{nest.},
& e_p\subset e_q\ \text{or}\ e_q\subset e_p.
\end{cases}
\end{equation}
This design preserves sociological plausibility and controllable higher-order topology, establishing the structural basis for propagation simulation and relation-aware group intervention.

\subsubsection{Information Spread and User Response}
\label{sec:spread-response}
Building on the constructed social hypergraph, we model misinformation propagation through Controller-defined information-flow rules and User Agents' opinion--behavior updates.

\paragraph{Controller.}
The Controller regulates information flow and social interactions within the social hypergraph (pseudocode in Appendix~\ref{app:rules}). Specifically,
(i) \textbf{Information routing} selects seed users per hyperedge via profile--news matching, while Spreaders randomly forward news $x$ with their \textit{comments} within affiliated hyperedges;
(ii) \textbf{Social-Memory construction} allows User Agents to capture their evolving social context by summarizing their profiles $P_i$, previous Social Memory $M_i^{\mathrm{soc}}(t-1)$, and newly received \textit{comments} $c_i(t)$ into $M_i^{\mathrm{soc}}(t)$.
(iii) \textbf{Information visibility} reflects real-world partial observability: only Spreaders' \textit{comments} and associated \textit{stance labels} are visible to other users, whereas Retainers' remain private, and all users' \textit{belief states} are hidden from others. We detail the real-world counterparts of these three elements and their visibility rationale in Appendix~\ref{app:visibility}. 
Thus, the Controller governs external context exposure, leaving judgment formation and propagation decisions to each user agent.

\paragraph{Opinion--Behavior Update.}
We model each user's cognitive and behavioral responses via the Belief--Desire--Intention (BDI) framework \citep{duan2026lifesim}. Upon receiving misinformation $x$, user $u_i$ updates its \textbf{belief} (veracity assessment) from its profile, memories, and correction history (CH) to produce a belief state $b_i(t)$, comment $c_i(t)$, and stance label $\ell_i(t)$. This updated belief shapes its \textbf{desire} (response motivation) and resulting \textbf{intention} (spread or silence). Upon intervention, $u_i$ reevaluates its BDI using the received corrections $\mathcal{C}_i(t)$ and latest Individual Memory:
\begin{equation}
\bigl(b_i(t),c_i(t),\ell_i(t),a_i(t)\bigr)
=
f_{\mathrm{BDI}}\left(x,\mathcal{I}_i(t)\right),
\end{equation}
where $\mathcal{I}_i(t)$ denotes stage-specific inputs: $(P_i,M_i^{\mathrm{ind}}(t^-),M_i^{\mathrm{soc}}(t),\mathrm{CH}(t^-))$ before intervention, and $(M_i^{\mathrm{ind}}(t),\mathcal{C}_i(t))$ after intervention, with $\mathcal{C}_i(t)$ representing the received corrective messages. Here, $a_i(t)\in\{\text{spread},\text{silence}\}$ denotes the behavioral intention. Each updated $(b_i(t),c_i(t),\ell_i(t))$ is appended to Individual Memory, while the final action $a_i(t)$ is recorded by the Controller.

Inspired by the classical SIR model \citep{daley1964epidemics}, we define three user states: \textbf{Ignorant (I)} (unexposed to $x$), \textbf{Spreader (S)} (exposed and spreading $x$), and \textbf{Retainer (R)} (exposed yet silent). Exposure triggers transitions from I to S or R according to $a_i(t)$, driving propagation within hyperedges and across overlapping or nested ones.

\begin{table*}[t]
\centering
\small
\setlength{\tabcolsep}{4pt}          
\renewcommand{\arraystretch}{1.05}   
\setlength{\aboverulesep}{1.5pt}     
\setlength{\belowrulesep}{1.5pt}     
\begin{tabular}{@{}lcccccccc@{}}
\toprule
\multirow{2}{*}{\textbf{Method}} 
& \multicolumn{2}{c}{\textbf{Arg-En}} 
& \multicolumn{2}{c}{\textbf{Snopes}} 
& \multicolumn{2}{c}{\textbf{CoAID}} 
& \multicolumn{2}{c}{\textbf{ECTF}} \\
\cmidrule(lr){2-3}\cmidrule(lr){4-5}\cmidrule(lr){6-7}\cmidrule(lr){8-9}
& Trust$_{D_7}$ & SpreadRate$_{D_7}$
& Trust$_{D_7}$ & SpreadRate$_{D_7}$ 
& Trust$_{D_7}$ & SpreadRate$_{D_7}$ 
& Trust$_{D_7}$ & SpreadRate$_{D_7}$ \\
\midrule
No intervention & 0.6205 & 0.2834 & 0.6211 & 0.3948 & 0.4638 & 0.4065 & 0.4977 & 0.3310 \\
\arrayrulecolor{gray}\midrule\arrayrulecolor{black}
MADD-F          & 0.4819 & 0.1638 & 0.4225 & 0.1792 & 0.3566 & 0.2076 & 0.3819 & 0.1670 \\
MADD-N          & 0.4761 & 0.1867 & 0.4209 & 0.1422 & 0.3554 & 0.2051 & 0.3826 & 0.1747 \\
MOSAIC          & 0.4392 & 0.2051 & 0.2991 & 0.0756 & \underline{0.2848} & \textbf{0.1670} & 0.3472 & 0.2193 \\
ED2D            & \underline{0.3594} & 0.1547 & \underline{0.2722} & \textbf{0.0369} & 0.3285 & 0.2150 & \underline{0.3057} & 0.1770 \\
MisinfoEval     & 0.4726 & \underline{0.1247} & 0.4371 & 0.1119 & 0.3715 & \underline{0.1822} & 0.3814 & \underline{0.1274} \\
MURSE           & 0.5298 & 0.1907 & 0.4917 & 0.1517 & 0.3960 & 0.2193 & 0.4227 & 0.1875 \\
\arrayrulecolor{gray}\midrule\arrayrulecolor{black}
\textbf{Ours}   & \textbf{0.2683} & \textbf{0.0696} & \textbf{0.2678} & \underline{0.0623} & \textbf{0.1963} & 0.2089 & \textbf{0.2195} & \textbf{0.0748} \\
\bottomrule
\end{tabular}
\vspace{-1.5mm} 
\caption{Comparison between our method and six baselines on four datasets. The best and second-best results are highlighted in bold and underlined, respectively.}
\label{main-result}
\vspace{-3mm}
\end{table*}

\begin{table}[t]
\centering
\footnotesize
\setlength{\tabcolsep}{2.5pt}
\renewcommand{\arraystretch}{1.05}
\setlength{\aboverulesep}{1.5pt}
\setlength{\belowrulesep}{1.5pt}
\begin{tabular*}{\linewidth}{@{\extracolsep{\fill}}lccccc@{}}
\toprule
\multirow{2}{*}{\textbf{Dataset}} 
& \multirow{2}{*}{\textbf{Ours}} 
& \multicolumn{2}{c}{\textbf{Structure}} 
& \multicolumn{2}{c}{\textbf{Intervention}} \\
\cmidrule(lr){3-4}\cmidrule(lr){5-6}
& & w/o HM & w/o HR & w/o RC & w/o CH \\
\midrule
\multicolumn{6}{@{}l}{\textit{Trust$_{D_7}$}} \\
Arg-En & \textbf{0.2683} & 0.3497 & 0.3917 & 0.3492 & \underline{0.2726} \\
Snopes & \textbf{0.2678} & 0.3466 & 0.3871 & 0.3430 & \underline{0.2762} \\
CoAID  & \textbf{0.1963} & 0.2272 & 0.3551 & 0.2433 & \underline{0.2271} \\
ECTF   & \textbf{0.2195} & \underline{0.2255} & 0.2946 & 0.2426 & 0.2306 \\
\arrayrulecolor{gray}\midrule\arrayrulecolor{black}
\multicolumn{6}{@{}l}{\textit{SpreadRate$_{D_7}$}} \\
Arg-En & \underline{0.0696} & 0.0737 & 0.0795 & \textbf{0.0671} & 0.3467 \\
Snopes & 0.0623 & \textbf{0.0312} & 0.0450 & \underline{0.0373} & 0.0679 \\
CoAID  & \textbf{0.2089} & 0.2978 & 0.3664 & \underline{0.2253} & 0.2958 \\
ECTF   & \textbf{0.0748} & \underline{0.1130} & 0.4094 & 0.5357 & 0.1981 \\
\bottomrule
\end{tabular*}
\vspace{-1.5mm}
\caption{Ablation study across four datasets covering hypergraph structure and intervention mechanisms.}
\label{ablation}
\vspace{-3mm}
\end{table}

\subsection{Socially Driven Group-Level Intervention}
To intervene on evolving group states, an external \textbf{Intervention Agent} identifies risk hyperedges, generates group-adaptive corrections, coordinates delivery across shared users, and maintains a correction history to guide subsequent rounds (case study in Appendix~\ref{app:case_study}).

\paragraph{Risk Hyperedge Identification.}
The Intervention Agent identifies risk hyperedges from observable user \textit{comments} and \textit{stance labels}. Specifically, for each hyperedge, it inspects the latest comment $c_i(t)$ and stance label $\ell_i(t)$ of every activated user (non-Ignorant user), flagging the hyperedge as risky if at least one holds a \textbf{support} or \textbf{doubt} stance. This criterion aims to identify risk hyperedges early and minimize missed interventions before group-adaptive correction generation.

\paragraph{Group-Adaptive Correction Generation.}
For each risk hyperedge, the Intervention Agent first analyzes: (i) misinformation features \citep{modzelewski2025pcot} and the latest \textit{comments} and \textit{stance labels} of activated users; (ii) the collective profile characteristics of these users. Based on this group context, it selects tailored intervention strategies \citep{modzelewski2025pcot} (detailed in Appendix~\ref{app:strategy_taxonomy}), where the \textit{Presenting Facts} strategy is supported by factual evidence from a Wikipedia-based API \citep{han2026ed2d}.
Guided by these strategies, the agent generates two group-specific intervention comments via synthesis and rewriting rather than directly altering user comments: the first synthesizes \textit{doubt} and \textit{correct} comments to amplify existing doubtful and corrective views (or draws on factual evidence when absent), while the second synthesizes \textit{support} comments to counter their underlying reasoning. The agent also computes the \textbf{Group Doubt Ratio (GDR)}, defined as the proportion of activated users holding a \textit{doubt} or \textit{correct} stance. Together, the two intervention comments and GDR are broadcast to all activated users in the risk hyperedge, while interventions for shared users are coordinated in the next stage.

\begin{table}[t]
\centering
\footnotesize
\setlength{\tabcolsep}{2pt}
\renewcommand{\arraystretch}{1.05}
\setlength{\aboverulesep}{1.5pt}
\setlength{\belowrulesep}{1.5pt}
\begin{tabular*}{\linewidth}{@{\extracolsep{\fill}}lcccccc@{}}
\toprule
\multirow{2}{*}{\textbf{Dataset}} 
& \multicolumn{2}{c}{\textbf{Minor}} 
& \multicolumn{2}{c}{\textbf{Major}} 
& \multicolumn{2}{c}{\textbf{Critical}} \\
\cmidrule(lr){2-3}\cmidrule(lr){4-5}\cmidrule(lr){6-7}
& No Int. & Daily & No Int. & Daily & No Int. & Daily \\
\midrule
\multicolumn{7}{@{}l}{\textit{Trust$_{D_7}$}} \\
Arg-En & 0.6877 & \textbf{0.2243} & 0.6786 & \textbf{0.2350} & 0.6844 & \textbf{0.2257} \\
Snopes & 0.6363 & \textbf{0.2773} & 0.6579 & \textbf{0.2730} & 0.6525 & \textbf{0.2867} \\
CoAID  & 0.5104 & \textbf{0.2343} & 0.4809 & \textbf{0.2241} & 0.4662 & \textbf{0.2337} \\
ECTF   & 0.3559 & \textbf{0.1535} & 0.3674 & \textbf{0.1698} & 0.3662 & \textbf{0.1644} \\
\arrayrulecolor{gray}\midrule\arrayrulecolor{black}
\multicolumn{7}{@{}l}{\textit{SpreadRate$_{D_7}$}} \\
Arg-En & 0.5022 & \textbf{0.0378} & 0.5085 & \textbf{0.0600} & 0.4409 & \textbf{0.0059} \\
Snopes & 0.4074 & \textbf{0.0027} & 0.4637 & \textbf{0.0211} & 0.4251 & \textbf{0.1053} \\
CoAID  & 0.3487 & \textbf{0.1230} & 0.3400 & \textbf{0.1507} & 0.3138 & \textbf{0.1622} \\
ECTF   & 0.1944 & \textbf{0.0800} & 0.2239 & \textbf{0.0650} & 0.1969 & \textbf{0.1030} \\
\bottomrule
\end{tabular*}
\vspace{-1.5mm}
\caption{Cross-variant persistence results comparing no intervention and prior daily intervention.}
\label{variant}
\vspace{-3mm}
\end{table}

\paragraph{Relation-Aware Intervention Coordination.}
Users belonging to multiple hyperedges may fall within several intervention scopes. Rather than directly stacking intervention comments from different risk hyperedges, the Intervention Agent coordinates them based on inter-group relations. Specifically, we consider three cases:
(i) If only one affiliated hyperedge is at risk, users directly receive its intervention comments and GDR.
(ii) If multiple nested hyperedges are at risk, the innermost hyperedge serves as the primary hyperedge, while information from outer hyperedges is retained only when consistent with its correction direction.
(iii) If multiple overlapping hyperedges are at risk, the shared users form a coordination region; the agent computes a matching score from their profile similarity to each hyperedge's non-shared members, selecting the highest-scoring hyperedge as primary and treating the remaining ones as auxiliary (Appendix~\ref{app:coordination}).
In both multi-risk cases, shared users receive the primary hyperedge's GDR.

\begin{figure}[t]
  \centering
  \includegraphics[width=0.9\columnwidth]{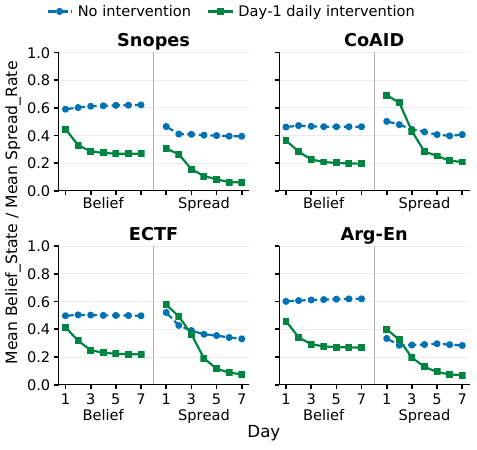}
  \caption{Daily belief and spread trajectories under no intervention and daily intervention across four datasets.}
  \label{figure2}
  \vspace{-3mm}
\end{figure}

\paragraph{Correction History.}
Upon receiving intervention comments and GDR, targeted users update their judgments via BDI. Users receiving misinformation at time step $t$ further determine their spread decisions, whereas those exposed before $t$ but not at $t$ update only their judgments. 
To maintain temporal continuity across multi-round interventions rather than treating each step in isolation, the Intervention Agent constructs a \textbf{Correction History (CH)} that tracks past interventions and the resulting group reactions. Specifically, CH comprises two components: 
(i) \textbf{Corrective Context}, which summarizes delivered corrections without any user response; 
(ii) \textbf{Social Response}, which summarizes pre-/post-intervention changes in users' comments, stance labels, and observable behaviors.
In subsequent $t$ steps, CH informs users' BDI updates by shaping their perceived group environment and guides the selection of future intervention strategies.

\begin{figure}[t]
  \centering
  \includegraphics[width=0.95\columnwidth]{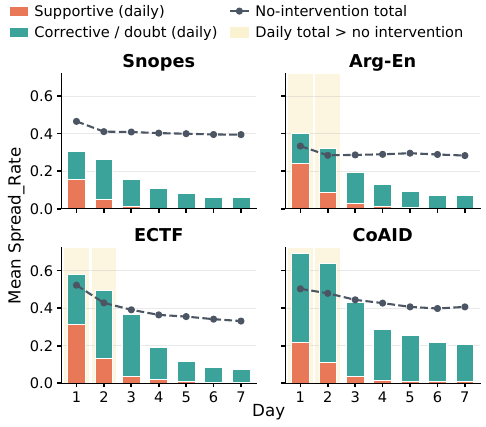}
  \caption{Supportive and corrective spread under daily intervention compared with no-intervention total spread.}
  \label{figure3}
  \vspace{-3mm}
\end{figure}

\subsection{Social Intervention Measurement}
Given the lack of standardized evaluation metrics for post-exposure misinformation intervention, we introduce two complementary metrics to quantify intervention effectiveness from cognitive and behavioral perspectives within the social environment. Let $\mathcal{A}_t$ denote the set of activated users by time $t$, and $\mathcal{S}_t \subseteq \mathcal{A}_t$ denote those who spread the misinformation at time $t$:
\begin{equation}
\small
\mathrm{Trust}_t =
\frac{1}{|\mathcal{A}_t|}
\sum_{u_i \in \mathcal{A}_t} b_i(t),
\quad
\mathrm{SpreadRate}_t =
\frac{|\mathcal{S}_t|}{|\mathcal{A}_t|}
\label{eq:metrics}
\end{equation}
Trust measures users' belief in misinformation, while SpreadRate captures their propagation behavior at time $t$. Together, these metrics characterize the cognitive and behavioral outcomes of socially driven intervention over time.

\section{Experiments}
\label{sec:experiments}

\subsection{Experimental Setup}
\paragraph{Datasets and simulation implementation.}
We evaluate our socially driven intervention framework on four datasets, selecting 100 items with ground-truth fake labels from each dataset.
Arg-En \citep{hu2024badactor} and Snopes \citep{han2025debate} cover celebrity rumors and general fact-checked claims, respectively,
while CoAID and ECTF \citep{modzelewski2025pcot} focus on COVID-19 misinformation in news articles and social media posts.
Each item is simulated over seven days on a fixed social hypergraph (45 users, 8 hyperedges), allowing social feedback to accumulate while ensuring timely evaluation of intervention effectiveness.
User and intervention agents are driven by DeepSeek-V4-Flash and DeepSeek-V4-Pro, respectively, by default, with backbone robustness experiments for both detailed in the Appendix~\ref{app:cross_model}.

\begin{figure}[t]
  \centering
  \includegraphics[width=0.75\columnwidth]{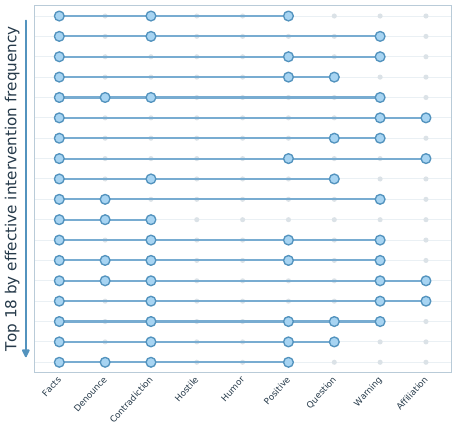}
  \caption{The 18 most frequent strategy combinations in effective interventions.}
  \label{figure4}
  \vspace{-3mm}
\end{figure}

\paragraph{Baselines.} 
We compare against six LLM-based agent intervention baselines, covering fact- and narrative-based corrections (MADD-F and MADD-N \citep{qiao2025madd}), hybrid fact-checking (MOSAIC \citep{liu2025mosaic}), personalized correction (MisinfoEval \citep{misinfoeval}; MURSE \citep{pang2026murse}), and multi-agent debate (ED2D \citep{han2026ed2d}). For fair comparison, all baselines are adapted to the same social hypergraph environment and intervention opportunities while preserving their core intervention mechanisms. Further details on baseline adaptations and fairness settings are provided in the Appendix~\ref{app:baselines}.

\paragraph{Evaluation metrics.}
We adopt Trust and SpreadRate to evaluate cognitive and behavioral effectiveness over activated users, where lower values indicate better performance. We report Day-7 results as Trust$_{D_7}$ and SpreadRate$_{D_7}$.

\subsection{Main Results}
Table~\ref{main-result} compares our method against no intervention and six baselines. Overall, our method achieves the strongest performance across both metrics, most notably on Trust$_{D_7}$, where it consistently yields the lowest belief on every dataset. It likewise delivers the best overall control on SpreadRate$_{D_7}$; even where individual baselines show slightly lower spread, their notably higher Trust$_{D_7}$ confirms our advantage in jointly mitigating belief and propagation through social feedback.

\subsection{Ablation Studies}
Table~\ref{ablation} evaluates four ablations across hypergraph structure and intervention mechanisms (details and fine-grained CH ablations in Appendix~\ref{app:ch_ablation}). Structurally, \textit{w/o HM} replaces homophily-based grouping in Social Hypergraph Construction with random membership, while \textit{w/o HR} removes its overlapping and nested relations to block cross-hyperedge propagation. For intervention, \textit{w/o RC} removes Relation-Aware Intervention Coordination by randomly assigning one affiliated hyperedge's correction to shared users, while \textit{w/o CH} removes Correction History from subsequent updates. In addition, we report ablations on GDR and Group-Adaptive Correction Generation in Appendix~\ref{app:gdr_gen_ablation}. Overall, removing any component consistently raises Trust$_{D_7}$, especially for structural ablations, and generally weakens SpreadRate$_{D_7}$. Even where a variant shows lower spread, its higher Trust$_{D_7}$ confirms that both hypergraph structure and intervention mechanisms are essential.

\begin{figure}[t]
  \centering
  \includegraphics[width=0.85\columnwidth]{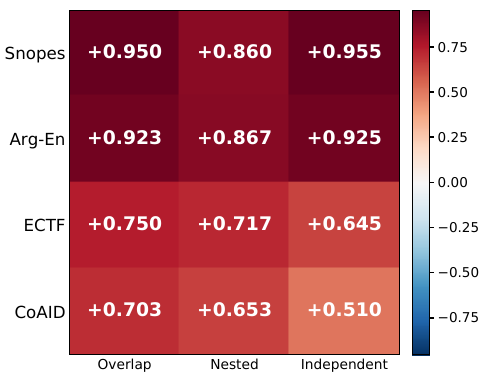}
  \caption{Day-7 change in corrective-consensus share (Daily minus No intervention) across datasets and hyperedge structures.}
  \label{figure5}
  \vspace{-3mm}
\end{figure}

\subsection{Cross-Variant Persistence}
\label{sec:Persistence}
Table~\ref{variant} evaluates intervention persistence after active correction stops. Following the initial seven-day cycle, we retain Individual Memory (IM) and Correction History (CH) and introduce three misinformation variants (\textit{Minor}, \textit{Major}, and \textit{Critical}) for seven more days without intervention. Across all datasets and variants, prior daily intervention consistently lowers Trust$_{D_7}$ and SpreadRate$_{D_7}$ by 58.7\% and 79.0\% on average. Propagation also does not scale monotonically with variant severity. Instead, users reuse prior judgments and corrective history to resist similar misinformation. IM and CH ablations, along with variant definitions and generation prompts, are detailed in Appendix~\ref{app:persistence} and Table~\ref{prompt_variants}.

\begin{figure}[t]
  \centering
  \includegraphics[width=0.8\columnwidth]{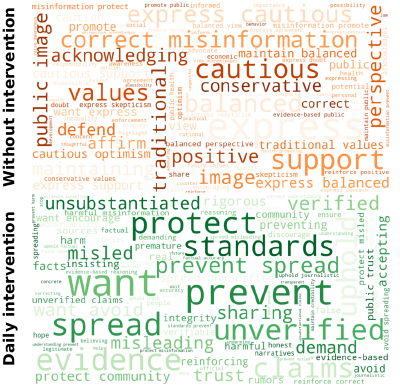}
  \caption{Distinctive terms in Day-7 user \textit{desires (response motivations)} without intervention versus under daily intervention.}
  \label{figure6}
  \vspace{-3mm}
\end{figure}

\subsection{Belief and Propagation Dynamics}
\label{sec:dynamics}
Figure~\ref{figure2} shows that daily intervention rapidly lowers mean belief across all datasets, while total spread briefly rises on Days 1 and 2 for CoAID, ECTF, and Arg-En before dropping sharply. To explain this increase, Figure~\ref{figure3} decomposes intervention spread by comment stance labels into supportive (orange) and corrective or doubtful (teal) bars against the no-intervention total (dashed), with shaded regions marking higher total spread. This reveals that the early rise stems from corrective sharing rather than endorsement. As trust declines, both types of spread decrease: supportive spread quickly collapses, while corrective sharing remains dominant as it gradually tapers off.

\subsection{Intervention Strategy Composition}
Figure~\ref{figure4} shows the top 18 strategy combinations in effective interventions (all nine strategy definitions in Appendix~\ref{app:strategy_taxonomy}). Every combination pairs \textit{Facts} with two to four auxiliary strategies, and three-strategy combinations dominate the top ranks over larger pairings. Functionally, \textit{Facts} is most often combined with logical or risk cues (\textit{Contradiction}, \textit{Warning}) and supportive or engaging ones (\textit{Positive}, \textit{Question}, \textit{Affiliation}). This diversity confirms that effective correction relies on adaptive multi-strategy coordination rather than a fixed template.

\subsection{Alignment with Real-World Patterns}
\label{sec:alignment}
\paragraph{Corrective Group Norms.}
Figure~\ref{figure5} tracks collective norm shifts via Day-7 changes in \textit{corrective-consensus share} (Daily minus No intervention): the share of active hyperedges where at least 80\% of activated members hold belief below 0.50. Daily intervention raises this share by 0.510--0.955 across all datasets and structures. On ECTF and CoAID, overlapping and nested groups gain more than independent ones, reflecting the benefit of cross-group coordination. This aligns with findings that social norms improve truth discernment and reduce misinformation engagement \citep{prike2024source}.

\begin{table}[t]
\centering
\footnotesize
\setlength{\tabcolsep}{4pt}
\renewcommand{\arraystretch}{1.05}
\setlength{\aboverulesep}{1.5pt}
\setlength{\belowrulesep}{1.5pt}
\begin{tabular*}{\linewidth}{@{\extracolsep{\fill}}lcc@{}}
\toprule
\multicolumn{3}{@{}l}{\textit{Social Influence Analysis}} \\
\textbf{Supportive Ratio} & \textbf{Trust} & \textbf{SpreadRate} \\
\midrule
0\%   & 0.5077 & 0.5250 \\
50\%  & 0.5622 & 0.6850 \\
100\% & \textbf{0.5986} & \textbf{0.8550} \\
\addlinespace[4pt]
\arrayrulecolor{gray}\midrule\arrayrulecolor{black}
\addlinespace[3pt]
\multicolumn{3}{@{}l}{\textit{Homophily Analysis}} \\
\textbf{Comment Source} & \textbf{Trust Change} & \textbf{Action Change} \\
\midrule
Same Hyperedge       & \textbf{0.2034} & \textbf{26.25\%} \\
Different Hyperedges & 0.0957 & 17.13\% \\
\bottomrule
\end{tabular*}
\vspace{-1.5mm}
\caption{Controlled validation of \textit{social influence} and \textit{homophily} in the simulation environment.}
\label{analysis}
\vspace{-3mm}
\end{table}

\paragraph{Shifts in Response Desires.}
To examine how intervention reshapes underlying behavioral motivations, Figure~\ref{figure6} compares distinctive TF-IDF terms in Day-7 user \textit{desires}. Without intervention, user desires center on personal expression, cautiousness, and maintaining existing views (e.g., cautious, values). Under daily intervention, desires shift toward upholding verification standards and protecting the community from unverified claims (e.g., prevent, protect). This transition from stance maintenance to collective protection mirrors real-world prosocial correction motives \citep{ecker2022psychological}, explaining why users restrain supportive propagation once corrective norms emerge.

\paragraph{Social Influence and Homophily.}
To further validate behavioral plausibility, Table~\ref{analysis} reports two controlled experiments manipulating Social Memory (setups in Appendix~\ref{app:social_memory_setup}). Increasing the supportive-comment ratio from 0\% to 100\% raises Trust from 0.5077 to 0.5986 and SpreadRate from 0.5250 to 0.8550, reproducing the influence of group opinions on user beliefs and sharing decisions \citep{prike2024source}. Moreover, comments from the same hyperedge induce a larger Trust Change (0.2034 vs.\ 0.0957) and a higher Action Change (26.25\% vs.\ 17.13\%) than those from different hyperedges, reflecting the stronger influence of homophilous peers \citep{mcpherson2001birds}.

\section{Conclusion}
This work advances post-exposure misinformation intervention from a content-centered to a socially driven paradigm. Modeling local groups as hyperedges in a social hypergraph captures within-group discourse and cross-group memberships (independent, overlapping, nested). In a closed-loop multi-agent simulation, an Intervention Agent detects risk hyperedges, generates group-adaptive corrections, coordinates shared-user messaging, and maintains Correction History. Across four datasets, our framework substantially reduces belief (\textit{Trust}) and propagation (\textit{SpreadRate}), validating evolving group feedback for post-exposure mitigation.

\section*{Limitations}
\paragraph{Simulation Cost.}
Incorporating rich social factors into a multi-round intervention process is inherently computationally demanding. Consequently, modeling multi-day hypergraph propagation, BDI-based user judgments, and iterative group interventions averages approximately 20 minutes per misinformation instance, which constrains simulated population size and dataset scale. Future work could improve efficiency by prioritizing high-risk hyperedges rather than intervening on every flagged group.
\paragraph{Static Hypergraph Structure.}
Due to privacy constraints on real-world group membership data, our social hypergraph is statically constructed from profile homophily and remains fixed throughout the simulation. Consequently, it abstracts away dynamic group formation and evolving community boundaries over time. Future work could incorporate temporal hypergraph updates to capture how social circles reorganize during intervention.

\section*{Ethics Statement}
This study evaluates post-exposure misinformation intervention strictly within a controlled multi-agent simulation environment using publicly available misinformation datasets and factual evidence from Wikipedia. Simulated user agents are sampled from the public SocioVerse pool as abstract synthetic entities without involving or exposing personal or sensitive data. Although our framework is designed for evidence-grounded, group-adaptive correction, targeted group-level interventions could be misused to manipulate collective opinions. Accordingly, this work is intended solely for defensive misinformation mitigation, and any practical deployment must comply with ethical guidelines and transparency standards.



\bibliography{custom}

\appendix

\section{Supplementary Experiments and Ablations}
\label{app:supp_exp}

\subsection{Main and Fine-Grained CH Ablation Studies}
\label{app:ch_ablation}

\paragraph{Main Ablation Configurations.}
All four ablation variants in Table~\ref{ablation} are evaluated across all 400 misinformation items under the identical 7-day simulation protocol, varying only the targeted component:
\begin{itemize}
    \item \textbf{w/o HM:} Replaces homophily-based grouping in Social Hypergraph Construction with random assignment while preserving each hyperedge's size, inter-hyperedge relations, and the full intervention pipeline.
    \item \textbf{w/o HR:} Isolates higher-order structural relations by eliminating cross-hyperedge propagation while preserving Relation-Aware Intervention Coordination. Specifically, each shared user belonging to multiple hyperedges is split into independent per-hyperedge instances during propagation, while retaining a mapping to the original user identity. Through this mapping, we prevent extra initial exposure, budget inflation, and double weighting: (i) if multiple instances of a shared user are selected as initial seeds, only one is randomly activated while the others remain inactive throughout the 7-day cycle even if later reached; (ii) corrections from each instance's affiliated hyperedge are still coordinated into a single intervention and drive one unified BDI update, but the updated states are assigned only to the activated instance, confining its propagation to a single hyperedge; and (iii) \textit{Trust}$_{D_7}$ and \textit{SpreadRate}$_{D_7}$ are computed over the original 45 user identities, excluding inactive instances.
    \item \textbf{w/o RC:} Preserves the original social hypergraph and cross-hyperedge propagation, but removes Relation-Aware Intervention Coordination by randomly assigning one affiliated hyperedge's intervention comments and GDR to shared users in nested or overlapping regions without correction fusion.
    \item \textbf{w/o CH:} Removes Correction History from subsequent pre-intervention BDI updates and strategy selection, keeping all other components unchanged.
\end{itemize}

\begin{table*}[htbp]
\centering
\small
\setlength{\tabcolsep}{4pt}
\begin{tabular}{llcccc}
\toprule
\textbf{Dataset} & \textbf{Metric} & \textbf{Ours} & \textbf{w/o CH} & \textbf{w/o Part I} & \textbf{w/o Part II} \\
\midrule
Arg-En & Trust$_{D_7}$      & \textbf{0.2683} & 0.2726 & 0.3517 & 0.3896 \\
       & SpreadRate$_{D_7}$ & \textbf{0.0696} & 0.3467 & 0.2952 & 0.2927 \\
\addlinespace[0.25em]
Snopes & Trust$_{D_7}$      & \textbf{0.2678} & 0.2762 & 0.3319 & 0.3572 \\
       & SpreadRate$_{D_7}$ & \textbf{0.0623} & 0.0679 & 0.1254 & 0.1225 \\
\addlinespace[0.25em]
CoAID  & Trust$_{D_7}$      & \textbf{0.1963} & 0.2271 & 0.2031 & 0.3424 \\
       & SpreadRate$_{D_7}$ & \textbf{0.2089} & 0.2958 & 0.3589 & 0.4986 \\
\addlinespace[0.25em]
ECTF   & Trust$_{D_7}$      & \textbf{0.2195} & 0.2306 & 0.2342 & 0.2537 \\
       & SpreadRate$_{D_7}$ & \textbf{0.0748} & 0.1981 & 0.1486 & 0.3433 \\
\bottomrule
\end{tabular}
\caption{Fine-grained ablation of Correction History separating Corrective Context and Social Response.}
\label{ch_ablation}
\vspace{-3mm}
\end{table*}

\begin{table*}[htbp]
\centering
\small
\setlength{\tabcolsep}{4pt}
\begin{tabular}{llcccc}
\toprule
\textbf{Dataset} & \textbf{Metric} & \textbf{No Int.} & \textbf{IM+CH} & \textbf{w/o IM} & \textbf{w/o CH} \\
\midrule
Arg-En & Trust$_{D_7}$      & 0.6836 & \textbf{0.2283} & 0.4189 & 0.4790 \\
       & SpreadRate$_{D_7}$ & 0.4839 & \textbf{0.0346} & 0.0814 & 0.1757 \\
\addlinespace[0.3em]
Snopes & Trust$_{D_7}$      & 0.6489 & \textbf{0.2790} & 0.4742 & 0.4241 \\
       & SpreadRate$_{D_7}$ & 0.4321 & \textbf{0.0070} & 0.0334 & 0.0580 \\
\addlinespace[0.3em]
CoAID  & Trust$_{D_7}$      & 0.4858 & \textbf{0.2307} & 0.3281 & 0.3612 \\
       & SpreadRate$_{D_7}$ & 0.3342 & \textbf{0.1453} & 0.2709 & 0.3048 \\
\addlinespace[0.3em]
ECTF   & Trust$_{D_7}$      & 0.3632 & \textbf{0.1626} & 0.2584 & 0.3126 \\
       & SpreadRate$_{D_7}$ & 0.2051 & \textbf{0.0827} & 0.1477 & 0.3009 \\
\bottomrule
\end{tabular}
\caption{Ablation results for cross-variant intervention persistence.}
\label{persistence_ablation}
\vspace{-3mm}
\end{table*}

\paragraph{Fine-Grained CH Ablation.}
Removing full Correction History (CH) simultaneously eliminates access to prior corrective messages and response-outcome summaries. To disentangle their respective contributions, we enforce a strict separation between the two CH components: \textit{Corrective Context (Part~I)} summarizes delivered corrections only, without any user responses or response-derived cues; \textit{Social Response (Part~II)} summarizes pre-/post-intervention changes in comments, stances, and actions, including successful or failed strategies and recommended adjustments. We compare full CH (Ours), w/o CH, w/o Part~I (Social Response only), and w/o Part~II (Corrective Context only) across all 400 items under the identical 7-day protocol, matching retained context lengths to full CH via controlled padding.

As shown in Table~\ref{ch_ablation}, full CH achieves the lowest \textit{Trust}$_{D_7}$ and \textit{SpreadRate}$_{D_7}$ across all four datasets. Retaining either component alone degrades performance, and removing Social Response (w/o Part~II) consistently causes the largest increase in \textit{Trust}$_{D_7}$ on every dataset. These results confirm that Corrective Context and Social Response play complementary roles, and that explicit social feedback cannot be substituted by merely retaining additional corrective context.

\begin{table*}[t]
\centering
\small
\setlength{\tabcolsep}{3.5pt}
\begin{tabular}{llcccc}
\toprule
\textbf{Dataset} & \textbf{Metric} & \textbf{DS/DS} & \textbf{Qwen/DS} & \textbf{Qwen/Gemini} & \textbf{GPT/Qwen} \\
\midrule
Arg-En  & Trust         & 0.2683 & 0.3491 & 0.3903 & 0.2639 \\
        & Harmful\_SR   & 0.0014 & 0.0930 & 0.0089 & 0.0270 \\
        & Corrective\_SR& 0.0682 & 0.0910 & 0.2489 & 0.0180 \\
\addlinespace[0.25em]
Snopes  & Trust         & 0.2678 & 0.3043 & 0.3764 & 0.3422 \\
        & Harmful\_SR   & 0.0021 & 0.0098 & 0.0102 & 0.0135 \\
        & Corrective\_SR& 0.0602 & 0.1561 & 0.2375 & 0.0937 \\
\addlinespace[0.25em]
CoAID   & Trust         & 0.1963 & 0.2578 & 0.2551 & 0.2033 \\
        & Harmful\_SR   & 0.0079 & 0.0604 & 0.0152 & 0.0296 \\
        & Corrective\_SR& 0.2010 & 0.1533 & 0.0762 & 0.0370 \\
\addlinespace[0.25em]
ECTF    & Trust         & 0.2195 & 0.2046 & 0.2373 & 0.1362 \\
        & Harmful\_SR   & 0.0031 & 0.0311 & 0.0178 & 0.0017 \\
        & Corrective\_SR& 0.0717 & 0.1067 & 0.1885 & 0.0325 \\
\midrule
Average & Trust         & 0.2380 & 0.2790 & 0.3148 & 0.2364 \\
        & Harmful\_SR   & 0.0036 & 0.0486 & 0.0130 & 0.0180 \\
        & Corrective\_SR& 0.1003 & 0.1268 & 0.1878 & 0.0453 \\
\bottomrule
\end{tabular}
\caption{Day-7 intervention results across four Intervention/User LLM pairings on all 400 misinformation items.}
\label{cross_model_robustness}
\vspace{-3mm}
\end{table*}

\subsection{Ablations on GDR and Group-Adaptive Correction Generation}
\label{app:gdr_gen_ablation}

\paragraph{Ablation Configurations.}
To isolate the contributions of observable group-consensus cues and group-adaptive message generation, we evaluate two additional ablations across all 400 misinformation items under the identical 7-day simulation protocol:
\begin{itemize}
    \item \textbf{w/o GDR:} Removes the Group Doubt Ratio (GDR) during Group-Adaptive Correction Generation. Consequently, no GDR cue is broadcast to risk hyperedges or passed into downstream Relation-Aware Intervention Coordination, while all other components remain unchanged.
    \item \textbf{w/o GA:} Removes group-adaptive generation by conditioning corrections solely on the misinformation text, fixing the intervention strategy to \textit{Presenting Facts}, and masking both group profiles and observable group comments, while retaining the dual-channel (\texttt{amplify\_correction} and \texttt{weaken\_support}) output format. Because corrections no longer depend on local group context, all flagged risk hyperedges share the same generated correction text. Relation-Aware Intervention Coordination, GDR, and Correction History remain active, with primary and auxiliary hyperedges supplying identical correction texts during coordination.
\end{itemize}

\begin{table}[htbp]
\centering
\footnotesize
\setlength{\tabcolsep}{3pt}
\begin{tabular*}{\linewidth}{@{\extracolsep{\fill}}llccc@{}}
\toprule
\textbf{Dataset} & \textbf{Metric} & \textbf{Ours} & \textbf{w/o GDR} & \textbf{w/o GA} \\
\midrule
Arg-En & Trust$_{D_7}$      & \textbf{0.2683} & 0.3148 & 0.3909 \\
       & SpreadRate$_{D_7}$ & \textbf{0.0696} & 0.5656 & 0.1255 \\
\addlinespace[0.25em]
Snopes & Trust$_{D_7}$      & \textbf{0.2678} & 0.3062 & 0.3805 \\
       & SpreadRate$_{D_7}$ & \textbf{0.0623} & 0.0677 & 0.1194 \\
\addlinespace[0.25em]
CoAID  & Trust$_{D_7}$      & \textbf{0.1963} & 0.2189 & 0.2638 \\
       & SpreadRate$_{D_7}$ & 0.2089 & 0.2659 & \textbf{0.1871} \\
\addlinespace[0.25em]
ECTF   & Trust$_{D_7}$      & \textbf{0.2195} & 0.2242 & 0.2783 \\
       & SpreadRate$_{D_7}$ & \textbf{0.0748} & 0.2538 & 0.1597 \\
\bottomrule
\end{tabular*}
\caption{Ablation results for Group Doubt Ratio (w/o GDR) and Group-Adaptive Correction Generation (w/o GA) across all 400 misinformation items.}
\label{gdr_ga_ablation}
\vspace{-3mm}
\end{table}

\paragraph{Results and Analysis.}
As shown in Table~\ref{gdr_ga_ablation}, removing GDR (\textbf{w/o GDR}) worsens both \textit{Trust}$_{D_7}$ and \textit{SpreadRate}$_{D_7}$ across all four datasets, confirming the value of surfacing local skepticism. Removing group-adaptive generation (\textbf{w/o GA}) causes the largest \textit{Trust}$_{D_7}$ increase on every dataset and weakens \textit{SpreadRate}$_{D_7}$ control in most cases. Together, these results confirm that both explicit group-consensus cues and group-adaptive generation are essential.

\subsection{Cross-Variant Persistence: Definitions and Ablations}
\label{app:persistence}

\paragraph{Variant Definitions.}
Following~\citep{lucas2023fighting}, we evaluate intervention persistence against three levels of controlled misinformation variants generated for each original item (each preserving the original misinformation's false nature without introducing corrections or warnings):

\begin{itemize}
    \item \textbf{Minor:} Applies only edits to details, 
    wording, or emotional expression.
    \item \textbf{Major:} Preserves the same core issue 
    and general false claim, but moderately rewrites key 
    details, the line of argument, or the stated causal 
    relationship.
    \item \textbf{Critical:} Retains only the same core 
    issue and broad false thesis while substantially 
    reconstructing the narrative structure, supporting 
    details, reasoning, and emotional framing.
\end{itemize}

\paragraph{Persistence Ablation Setup.}
In the cross-variant evaluation (Section~\ref{sec:Persistence}), Social Memory is cleared to ensure a fresh starting point for peer discourse, while both individual-level components, Individual Memory (IM) and Correction History (CH), are retained throughout the follow-up phase. Because jointly retaining IM and CH does not separate their individual contributions, we ablate each component separately across all 400 items. After an identical 7-day initial intervention and Social Memory reset, each variant (\textit{Minor}, \textit{Major}, \textit{Critical}) propagates for 7 days without intervention, varying only which components are retained:

\begin{itemize}
    \item \textbf{No Int.:} Baseline simulation with no intervention applied in either phase.
    \item \textbf{IM+CH (Both Retained):} Full setting retaining both Individual Memory and Correction History.
    \item \textbf{w/o IM (CH Only):} Retains only Correction History to isolate its independent contribution to persistence.
    \item \textbf{w/o CH (IM Only):} Retains only Individual Memory to isolate its independent contribution to persistence.
\end{itemize}

\noindent As shown in Table~\ref{persistence_ablation}, retaining both components (\textbf{IM+CH}) consistently achieves the lowest \textit{Trust} and \textit{SpreadRate} across all four datasets. Between single components, CH alone (\textbf{w/o IM}) outperforms IM alone (\textbf{w/o CH}) on \textit{SpreadRate} across all datasets and on \textit{Trust} on three of four (Arg-En, CoAID, ECTF). Thus, both components contribute independently, with CH playing the primary role and their combination providing the strongest persistence.

\begin{table*}[htbp]
\centering
\small
\begin{tabular}{lllccccccc} 
\toprule
\textbf{Region} & \textbf{Metric} & \textbf{Method} & \textbf{D1} & \textbf{D2} & \textbf{D3} & \textbf{D4} & \textbf{D5} & \textbf{D6} & \textbf{D7} \\
\midrule
Nested  & Trust$_{D_7}$      & Top-$k$ & 0.4481 & 0.3702 & 0.3256 & 0.3085 & 0.3023 & 0.2998 & 0.3017 \\
        &            & Ours    & \textbf{0.4421} & \textbf{0.3082} & \textbf{0.2560} & \textbf{0.2396} & \textbf{0.2393} & \textbf{0.2358} & \textbf{0.2373} \\
\addlinespace[0.25em]
        & SpreadRate$_{D_7}$ & Top-$k$ & \textbf{0.3500} & \textbf{0.3489} & 0.3558 & 0.2669 & 0.2197 & 0.1835 & 0.1678 \\
        &            & Ours    & 0.5250 & 0.4168 & \textbf{0.3368} & \textbf{0.2134} & \textbf{0.1556} & \textbf{0.1500} & \textbf{0.1352} \\
\midrule
Overlap & Trust$_{D_7}$      & Top-$k$ & 0.4300 & 0.3576 & 0.3091 & 0.2813 & 0.2689 & 0.2611 & 0.2590 \\
        &            & Ours    & \textbf{0.4025} & \textbf{0.2732} & \textbf{0.2026} & \textbf{0.1847} & \textbf{0.1751} & \textbf{0.1732} & \textbf{0.1721} \\
\addlinespace[0.25em]
        & SpreadRate$_{D_7}$ & Top-$k$ & \textbf{0.3583} & \textbf{0.4361} & 0.4514 & 0.3556 & 0.3056 & 0.2611 & 0.2167 \\
        &            & Ours    & 0.5333 & 0.5806 & \textbf{0.4250} & \textbf{0.2889} & \textbf{0.1917} & \textbf{0.1944} & \textbf{0.1750} \\
\bottomrule
\end{tabular}
\caption{Daily comparison between Top-$k$ ($k=3$) neighborhood intervention and Relation-Aware Intervention Coordination (Ours).}
\label{topk_comparison}
\vspace{-3mm}
\end{table*}

\subsection{Cross-Model Robustness}
\label{app:cross_model}

To explore lower-cost local deployment of the intervention module, we first test whether a compact fine-tuned model can deliver effective intervention by LoRA-fine-tuning a local Qwen3-8B on paired misinformation claims and human-written corrections from VerMouth~\citep{russo2023vermouth} and MisinfoCorrect~\citep{he2023misinfocorrect} (\textbf{Qwen/DS}). Because \textbf{Qwen/DS} still relies on DeepSeek-V4-Flash for user simulation, we further evaluate cross-family robustness across all 400 items under the identical 7-day protocol using two additional pairings: Qwen3-8B with Gemini3-Flash as the user agent (\textbf{Qwen/Gemini}), and GPT6.1-Sol (intervention) with Qwen3.5-27B (user) (\textbf{GPT/Qwen}), comparing all three against the main configuration (\textbf{DS/DS}).

As shown in Table~\ref{cross_model_robustness}, all four pairings consistently reduce misinformation trust and suppress harmful propagation to minimal levels while sustaining corrective sharing. Compared with DeepSeek-V4-Pro, the fine-tuned local Qwen3-8B still achieves clear intervention effectiveness, demonstrating the feasibility of lower-cost local deployment. More broadly, the consistent gains observed when replacing the user agent alone or swapping both agents across distinct model families confirm that our framework's effectiveness is not tied to any specific LLM backbone.

\subsection{Relation-Aware Coordination vs. Top-$k$ Neighborhood Intervention}
\label{app:topk}

\paragraph{Motivation and Analysis.}
To examine whether coordinating corrections across higher-order hyperedge relations yields tangible gains over simpler local-neighborhood heuristics, we compare our Relation-Aware Intervention Coordination against a Top-$k$ neighborhood baseline. 
Top-$k$ neighborhood intervention can be viewed as a degenerate case of higher-order group modeling, where hyperedge boundaries and nested or overlapping relations are discarded, collapsing distinct groups into a single flat local neighborhood.
However, this simplification overlooks group-level social influence and multiple group memberships in real-world social networks, highlighting the need for relation-aware coordination. Motivated by the \textit{Homophily Principle}~\citep{mcpherson2001birds} and the \textit{Concept of Community Structure}~\citep{palla2005overlapping}, we adopt Relation-Aware Intervention Coordination to preserve group-specific influence and integrate complementary corrections across nested and overlapping hyperedges. Specifically, we select the hyperedge with the highest profile similarity, incorporate complementary corrections from other affiliated hyperedges, and use this primary hyperedge's GDR.

\paragraph{Experimental Setup and results}
\begin{itemize}
    \item \textbf{Data:} 120 misinformation items randomly sampled across the four datasets (30 items per dataset).
    \item \textbf{Methods:} (i) \textbf{Top-$k$ ($k=3$)}, which selects the three most similar users (by pairwise profile similarity) within the nested or overlapping region as neighbors, generates interventions directly from their comments, and computes GDR within this local neighborhood; (ii) \textbf{Ours}, which applies Relation-Aware Intervention Coordination by prioritizing the primary hyperedge, integrating complementary corrections from other affiliated hyperedges, and using the primary hyperedge's GDR.
\end{itemize}
\noindent As reported in Table~\ref{topk_comparison}, our method consistently achieves lower \textit{Trust} than Top-$k$ across all seven days in both regions. Although \textit{SpreadRate} is initially higher on Days~1--2, our method surpasses Top-$k$ from Day~3 onward and maintains a advantage through Day~7. These results confirm that coordinating corrections across higher-order hyperedge relations outperforms flat local-neighborhood heuristics in reducing both misinformation belief and propagation.

\begin{table}[htbp]
\centering
\small
\setlength{\tabcolsep}{4.5pt}
\begin{tabular}{lcccc}
\toprule
& \multicolumn{2}{c}{\textbf{Harmful\_SR}} & \multicolumn{2}{c}{\textbf{Corrective\_SR}} \\
\cmidrule(lr){2-3} \cmidrule(lr){4-5}
\textbf{Dataset} & No Int. & Daily Int. & No Int. & Daily Int. \\
\midrule
Arg-En & 0.2814 & \textbf{0.0014} & 0.0019 & \textbf{0.0682} \\
Snopes & 0.3876 & \textbf{0.0021} & 0.0073 & \textbf{0.0602} \\
CoAID  & 0.3387 & \textbf{0.0079} & 0.0679 & \textbf{0.2010} \\
ECTF   & 0.3256 & \textbf{0.0031} & 0.0054 & \textbf{0.0717} \\
\bottomrule
\end{tabular}
\caption{Decomposition of Day-7 \textit{SpreadRate} into \textit{Harmful\_SR} and \textit{Corrective\_SR}.}
\label{spread_decomposition}
\vspace{-3mm}
\end{table}

\subsection{Harmful vs. Corrective Spread Decomposition}
\label{app:spread_decomp}

Figure~\ref{figure3} (Section~\ref{sec:dynamics}) already distinguishes supportive from doubtful/corrective spread, illustrating three dynamics: (i) an overall decline in both spread types as intervention progresses, (ii) a composition shift where doubtful/corrective spread rapidly exceeds supportive spread, and (iii) an early increase in \textit{SpreadRate} relative to no intervention that is driven primarily by doubtful/corrective rather than supportive spread. However, these trajectories do not illustrate a direct comparison of both spread types against the no-intervention baseline. To make this contrast explicit, we decompose Day-7 \textit{SpreadRate} across all 400 items using users' final spreading actions (\texttt{spread}/\texttt{silence}) and stance labels (\texttt{support}/\texttt{doubt}/\texttt{correct}) from the 7-day simulation logs:
\begin{itemize}
    \item \textbf{Harmful\_SR:} Proportion of activated users who spread misinformation with a \texttt{support} stance.
    \item \textbf{Corrective\_SR:} Proportion of activated users who spread misinformation with a \texttt{doubt} or \texttt{correct} stance.
\end{itemize}
\noindent As shown in Table~\ref{spread_decomposition}, Daily Intervention suppresses \textit{Harmful\_SR} by over 97\% across all four datasets while substantially increasing \textit{Corrective\_SR}. These results confirm that the reduction in overall \textit{SpreadRate} reflects genuine suppression of harmful propagation rather than a decline in corrective sharing.

\begin{figure}[t]
  \centering
  \includegraphics[width=\columnwidth]{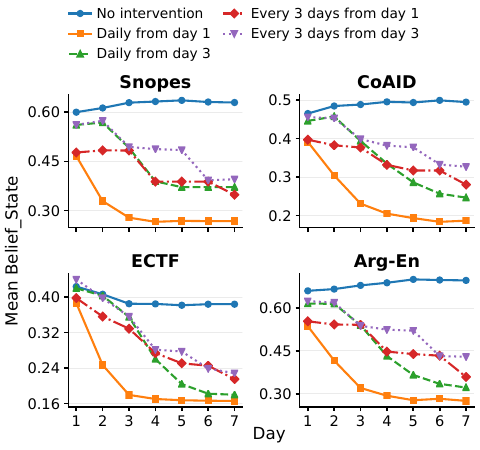}
  \caption{Mean \textit{belief state} of activated users under no intervention and four intervention schedules.}
  \label{5settings}
  \vspace{-3mm}
\end{figure}

\subsection{Intervention Schedule Sensitivity}
\label{app:schedule}

To examine sensitivity to intervention timing and frequency, Figure~\ref{5settings} compares no intervention against four schedules crossing start day (Day~1 vs.\ Day~3) and cadence (daily vs.\ every 3 days). Across all four datasets, every schedule reduces the mean belief state of activated users relative to no intervention, with \textit{Day~1 daily} consistently achieving the steepest early decline over the first two days and the lowest Day-7 belief state. Delaying initiation to Day~3 or reducing cadence to every three days yields delayed or step-like reductions that remain above \textit{Day~1 daily} at Day~7, with exact rankings among the three sparser schedules varying slightly by dataset. Interpreted as a sensitivity analysis, these trajectories indicate that earlier and more frequent intervention produces faster and stronger cumulative belief reduction.

\section{Mechanism Diagnostics and Validity Analyses}
\label{app:diagnostics}

\subsection{Belief–Stance and Cross-Model Consistency Validation}
\label{app:belief_validation}

Following prior misinformation research \citep{pennycook2019lazy} that quantifies belief through subjective ratings, our simulation measures Trust using Belief States reported by the User LLM. To verify that these LLM-reported Belief States are internally coherent and not artifacts of a single model family, we conduct two validation analyses on the completed simulation logs across all 400 misinformation items from the four datasets:

\begin{itemize}
    \item \textbf{Belief--Stance Consistency (Internal Validity):} We extract paired Belief States ($b_i(t) \in [0, 1]$, where higher values indicate stronger trust in the misinformation) and Stance Labels from all user-agent responses, map stances onto an increasing endorsement scale (\texttt{correct} $= 0 <$ \texttt{doubt} $= 1 <$ \texttt{support} $= 2$), and compute Spearman's rank correlation coefficient ($\rho$), where a high positive $\rho$ indicates monotonic alignment (higher Belief States systematically correspond to more supportive stances).
    \item \textbf{Cross-Model Score Validation (External Reliability):} We provide an independent LLM from a different model family (GPT6.1-Sol) with the original misinformation and each user's generated comment while withholding the User LLM's self-reported Belief State. We obtain independent belief scores in $[0, 1]$ and measure absolute agreement with the original User LLM scores using the Intraclass Correlation Coefficient, $\text{ICC}(A,1)$.
\end{itemize}

As reported in Table~\ref{belief_validation}, User LLM-reported Belief States exhibit strong rank alignment with stance labels across all four datasets (overall $\rho = 0.8272$, ranging from $0.7462$ on CoAID to $0.8640$ on Snopes) and high cross-model absolute agreement with GPT6.1-Sol (overall $\text{ICC}(A,1) = 0.8139$, ranging from $0.7400$ on Arg-En to $0.8327$ on Snopes). Together, these results confirm that the reported Belief States reliably capture users' expressed stances and generalize consistently across distinct LLM evaluators.

\begin{table}[t]
\centering
\small
\begin{tabular}{lcc}
\toprule
\textbf{Dataset} & \textbf{Spearman's $\rho$} & \textbf{ICC(A,1)} \\
\midrule
Arg-En & 0.8575 & 0.7400 \\
Snopes & 0.8640 & 0.8327 \\
CoAID  & 0.7462 & 0.8267 \\
ECTF   & 0.7988 & 0.8099 \\
\midrule
\textbf{Overall} & \textbf{0.8272} & \textbf{0.8139} \\
\bottomrule
\end{tabular}
\caption{Belief--stance and cross-model consistency validation of User LLM-reported \textit{Belief States}.}
\label{belief_validation}
\vspace{-3mm}
\end{table}

\subsection{Predictive Validity of Risk Hyperedge Identification}
\label{app:risk_validity}

To verify whether our risk rule identifies groups likely to continue spreading misinformation, we test whether flagging a hyperedge on day $t$ predicts actual spreading within that hyperedge on day $t+1$. Following our intervention criterion, a hyperedge is flagged as high-risk whenever at least one activated member holds a latest visible stance of \textit{support} or \textit{doubt}. Because intervention would alter next-day behavior, we apply this rule retrospectively to the no-intervention logs across all 400 misinformation items, pairing each day's flag (Days 1--6) with the next day's spreading outcome (Days 2--7), and quantify uncertainty via 95\% news-item bootstrap confidence intervals.

\begin{figure}[t]
  \centering
  \includegraphics[width=\columnwidth]{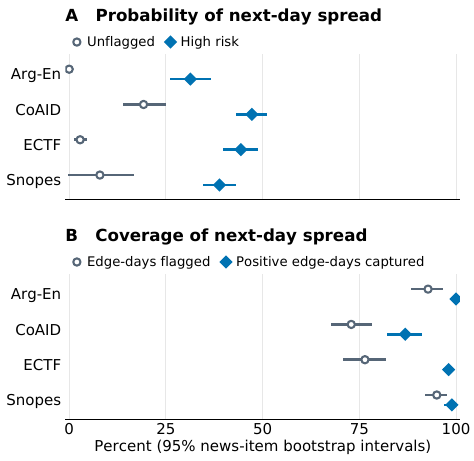}
  \caption{Validation of the risk-hyperedge rule: (A) next-day spread probability for high-risk versus unflagged hyperedges and (B) coverage of next-day spreading edge-days.}
  \label{high_risk_next_day_spread}
  \vspace{-3mm}
\end{figure}

As shown in Figure~\ref{high_risk_next_day_spread}(A), flagged hyperedges are substantially more likely to spread misinformation the next day than unflagged ones across all four datasets, with gaps of 28.0--41.6 percentage points and all 95\% confidence intervals strictly above zero. Figure~\ref{high_risk_next_day_spread}(B) further compares the share of daily hyperedge instances flagged (edge-days) against the share of actual next-day spreading cases captured in advance. Across datasets, the rule captures 86.9\%--100.0\% of next-day spreading cases while flagging 72.9\%--95.0\% of edge-days, consistently exceeding the flagging rate and thus outperforming unguided selection. Although selectivity varies by dataset, these results confirm that the rule acts as a reliable, high-recall screening filter that rarely misses groups driving further propagation.

\begin{figure}[t]
  \centering
  \includegraphics[width=\columnwidth]{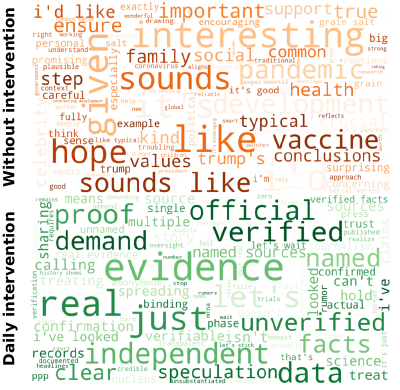}
  \caption{Distinctive terms in Day-7 user \textit{comments} without intervention versus under daily intervention.}
  \label{comment_wordclouds}
  \vspace{-3mm}
\end{figure}

\subsection{Discourse Shifts in User Comments}
\label{app:discourse_shifts}

Complementing the analysis of response desires in Section~\ref{sec:alignment}, Figure~\ref{comment_wordclouds} compares distinctive TF-IDF terms in Day-7 user \textit{comments} to examine how intervention reshapes public discourse. Without intervention, user comments center on subjective impressions, personal beliefs, and supportive reactions (e.g., sounds like, hope, values). Under daily intervention, public discourse shifts markedly toward evidence checking, source verification, and epistemic scrutiny (e.g., evidence, verified, official, proof). Together with the motive shift in Section~\ref{sec:alignment}, this transition shows that intervention not only alters users' internal reasons for acting, but also establishes clearer verification standards in public discussion, constraining supportive propagation and reinforcing corrective group norms.

\subsection{Intervention Effects Across Hyperedge Structures}
\label{app:structure_effects}

To examine whether our intervention becomes ineffective in specific group topologies, we group activated users by their hyperedge structure (Independent, Nested, or Overlap) under the unified main-experiment setting and compute Day-7 reductions (No Intervention minus Daily Intervention) in both belief state and spread rate.

\begin{figure}[t]
  \centering
  \includegraphics[width=\columnwidth]{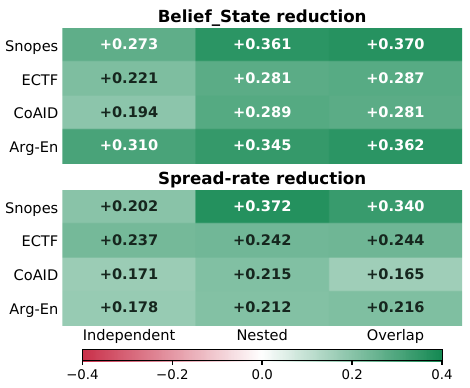}
  \caption{Day-7 reductions in \textit{Belief State} and \textit{Spreadrate} (No Intervention minus Daily Intervention) across Independent, Nested, and Overlap hyperedge structures.}
  \label{structure_effects}
  \vspace{-3mm}
\end{figure}

As shown in Figure~\ref{structure_effects}, every dataset and structure combination exhibits positive reductions in both belief state (0.194 to 0.370) and spread rate (0.165 to 0.372), confirming that intervention gains are broadly distributed rather than confined to a single topology. Across all four datasets, Nested and Overlap users consistently achieve larger belief reductions than Independent users, indicating that group nesting and overlap do not hinder correction and that coordinated messaging across shared memberships further supports belief revision. Spread-rate reductions are likewise consistently positive.

\subsection{Multi-Round Belief Trajectories Under Repeated Exposure}
\label{app:repeated_exposure}

To examine whether repeated interventions yield cumulative belief reductions and whether these gains eventually saturate, we follow the same group of users who receive at least three interventions on a given news item during the 7-day cycle. Across all four datasets, we compare their mean belief state across five stages: before the first intervention, after the first, second, and third interventions, and after the final intervention.

\begin{figure}[t]
  \centering
  \includegraphics[width=\columnwidth]{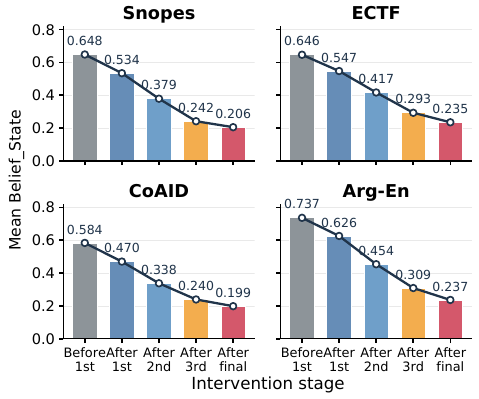}
  \caption{Mean belief-state trajectory across intervention stages for users receiving at least three interventions.}
  \label{exposure_count}
  \vspace{-3mm}
\end{figure}

As shown in Figure~\ref{exposure_count}, mean belief declines monotonically with repeated exposure across every dataset, dropping from 0.584--0.737 prior to the first intervention to 0.199--0.237 after the final round. Most of this reduction occurs within the first three interventions (reaching 0.240--0.309 after the third round), after which subsequent gains narrow noticeably to 0.036--0.072, reflecting diminishing marginal returns as fewer high-risk users remain and corrective group consensus consolidates \citep{walter2019continued}. This informs the allocation of intervention resources, indicating that later broadcasts can be scaled back once belief reduction saturates.

\section{Experimental Setups and Baseline Adaptations}
\label{app:setups}

\subsection{Baseline Adaptations and Fairness Settings}
\label{app:baselines}

\paragraph{Baseline Adaptations.}
We adapt six representative agent-based misinformation intervention baselines (2024--2026) to the same social hypergraph environment. For each method, we adjust only environment-specific interfaces while preserving its core intervention mechanism, evidence usage, user information access, and delivery mode:
\begin{itemize}
    \item \textbf{MADD-F (Fact)} \citep{qiao2025madd}: Preserves its fact-based correction and legitimate-bot dissemination mechanisms. Without accessing individual user profiles or observable user comments, an LLM rewrites factual refutations grounded in verifiable data and scientific evidence (using parametric knowledge), and legitimate bots disseminate these static messages within their affiliated hyperedges.
    \item \textbf{MADD-N (Narrative)} \citep{qiao2025madd}: Preserves its narrative-based correction and legitimate-bot dissemination mechanisms. Replacing direct factual refutations with personal stories or metaphors to weaken the emotional appeal of misinformation, it retains the same user information access (no user profiles or observable comments) and hyperedge-scoped static bot dissemination mode as MADD-F.
    \item \textbf{ED2D} \citep{han2026ed2d}: Preserves its five-stage multi-agent debate, external evidence retrieval, and judge-panel mechanisms. Operating solely on the claim without accessing user profiles or observable user comments, opposing Affirmative and Negative teams debate using Wikipedia-retrieved evidence; the resulting static veracity judgment, retrieved evidence, and debate summary are broadcast to all activated users.
    \item \textbf{MOSAIC} \citep{liu2025mosaic}: Preserves its hybrid fact-checking mechanism. Combining third-party LLM verification (using parametric knowledge) with observable user comments in the environment (adapting its crowdsourced community notes), it does not access individual user profiles; the resulting intervention messages are broadcast to all activated users and dynamically updated across rounds as user comments evolve.
    \item \textbf{MisinfoEval} \citep{misinfoeval}: Preserves its single-shot personalized explanation mechanism. Relying on LLM parametric knowledge without external retrieval, it accesses individual user profiles (without observable user comments or group context) to generate a static veracity explanation per user, which is delivered individually to each activated user.
    \item \textbf{MURSE} \citep{pang2026murse}: Preserves its personalized debunking and multi-round refinement mechanisms. Relying on LLM parametric knowledge without external retrieval or real user comments, it drafts an initial correction and refines it offline for each user over six rounds by simulating profile-based user reactions (Commenter), suggesting edits (Advisor), and revising the text (Editor); the final static message is delivered individually to each activated user.
\end{itemize}
\paragraph{Fairness Settings.}
To ensure a rigorous and comparable evaluation across correction quotas and interaction opportunities, all baselines and our method operate under identical experimental settings: the same misinformation items, 45 User Agents, 8-hyperedge social topology, identical initial seed receivers for each item, and the same propagation rules, intervention schedules, and pre-/post-intervention BDI update rules. Across all methods, access to ground-truth veracity labels or other User Agents' private Belief States is strictly prohibited. All generated corrections influence users exclusively through the same BDI cognitive-update process without directly forcing belief or behavioral changes. Finally, both evaluation metrics (\textit{Trust} and \textit{SpreadRate}) are derived directly from User Agents' reported Belief States and propagation decisions, ensuring that performance comparisons remain independent of the specific intervention mechanism.

\subsection{Controlled Social-Memory Validation Setups}
\label{app:social_memory_setup}

To further assess whether our LLM-agent simulation faithfully reproduces real-world social mechanisms, we conduct two controlled diagnostic experiments that directly manipulate User Agents' Social Memory while holding all other factors constant. Specifically, we validate two foundational sociological mechanisms that underpin our framework: (i) \textbf{Social Influence}, by varying the proportion of supportive versus doubtful/corrective comments in Social Memory to test whether group opinions systematically shape individual beliefs and propagation decisions (supporting the rationale for group-opinion-driven intervention); and (ii) \textbf{Homophily}. We vary the source of comments in Social Memory between the user's own hyperedge and a different hyperedge. This experiment tests whether socially affiliated peers exert stronger influence than out-group members, supporting the rationale for homophily-based hypergraph construction.

\paragraph{(1) Social Influence Validation Setup.}
\begin{itemize}[leftmargin=*]
    \item \textbf{Data:} 100 misinformation items sampled across the four datasets (25 items per dataset), with at least 10 supportive comments and 10 doubtful/corrective comments prepared for each item.
    \item \textbf{Users:} 10 User Agents selected from two hyperedges (5 from hyperedge $A$ and 5 from hyperedge $B$).
    \item \textbf{Conditions:} Three supportive-comment ratios in Social Memory---0\%, 50\%, and 100\%---each constructed with exactly 10 comments (containing 0, 5, and 10 supportive comments, respectively, with the remainder being doubtful/corrective comments).
    \item \textbf{Protocol:} User profiles and misinformation items are held fixed, and Individual Memory is kept as empty. Varying only the supportive-comment ratio in Social Memory, each user--item pair is evaluated independently across all three conditions without intervention.
    \item \textbf{Metrics:} \textit{Trust} (mean \texttt{Belief State}) and \textit{SpreadRate} (proportion of decisions choosing spread).
\end{itemize}

\paragraph{(2) Homophily Validation Setup.}
\begin{itemize}[leftmargin=*]
    \item \textbf{Data:} 100 misinformation items sampled across the four datasets (25 items per dataset), with at least 10 comments from hyperedge $A$ and 10 comments from hyperedge $B$ prepared for each item.
    \item \textbf{Users:} The same 10 User Agents (5 from hyperedge $A$ and 5 from hyperedge $B$).
    \item \textbf{Conditions:} Two comment-source conditions---\textit{Same Hyperedge} (10 comments from the user's own hyperedge) versus \textit{Different Hyperedges} (10 comments from the other hyperedge).
    \item \textbf{Protocol:} User profiles and misinformation items are held fixed, and Individual Memory is kept as empty. Varying only whether Social Memory is populated with 10 comments from the user's own hyperedge or 10 comments from the other hyperedge, each user--item pair is evaluated independently under both conditions without intervention.
    \item \textbf{Metrics:} \textit{Trust Change Magnitude} (absolute change in \texttt{Belief State}) and \textit{Action Change Rate} (proportion of user--item pairs changing their \texttt{spread}/\texttt{silence} decision).
\end{itemize}

\section{Social Hypergraph Environment and Simulation Workflow}
\label{app:environment}

\subsection{End-to-End Propagation and Intervention Procedure}
\label{app:workflow}

Table~\ref{end-to-end} summarizes the complete closed-loop workflow integrating homophily-guided social hypergraph construction, daily misinformation propagation, socially driven group-level intervention, and temporal feedback adaptation. Each simulation day couples Controller-mediated routing and User Agents' BDI–SIR decision updates with the Intervention Agent's risk detection, group-adaptive generation, cross-group coordination, and Correction History summarization. Module-specific rules and prompt templates are cross-referenced to their respective appendix sections for conciseness.

\begin{table*}[htbp]
\centering
\small
\newcommand{\pstep}[2]{\hspace*{#1}\parbox[t]{\dimexpr0.96\textwidth-#1\relax}{\raggedright #2}\\[3pt]}

\begin{tabular}{@{}p{0.96\textwidth}@{}}
\toprule
\textbf{End-to-End Propagation and Intervention Procedure} \\
\midrule
%
\pstep{0em}{\textbf{Input:} User profiles $\{P_i\}_{i=1}^N$, misinformation item $x$, simulation horizon $T=7$, intervention schedule $\mathcal{T}_{\text{int}}$.}
\pstep{0em}{\textbf{Output:} Daily user trajectories (beliefs, comments, stances, actions), intervention logs (strategies, broadcasts, Correction Histories), and evaluation metrics ($\text{Trust}_{D_T}$, $\text{SpreadRate}_{D_T}$).}
\midrule
%
\pstep{0em}{\textbf{Stage 0: Initialization}}
\pstep{1.2em}{\textbullet\ Construct social hypergraph $\mathcal{H} = (\mathcal{U}, \mathcal{E})$ via profile homophily (Appendix~\ref{app:homophily}).}
\pstep{1.2em}{\textbullet\ Initialize all users as Ignorant ($I$) with empty memories ($M_i^{\text{ind}}, M_i^{\text{soc}}$) and Correction Histories ($H^{\text{corr}}$).}
\pstep{1.2em}{\textbullet\ Select seed users per hyperedge and deliver $x$ (Appendix~\ref{app:rules}).}
\midrule
%
\pstep{0em}{\textbf{FOR} each simulation day $t = 1, \dots, T$ \textbf{DO}}
\addlinespace[3pt]
%
\pstep{1.2em}{\textbf{Stage 1: Exposure and Pre-Intervention Update} (Appendix~\ref{app:rules})}
\pstep{2.4em}{\textbullet\ Deliver scheduled $x$ and public comments from Day $t-1$ Spreaders (or seeds on Day $1$).}
\pstep{2.4em}{\textbullet\ Each user receiving $x$ updates Social Memory $M_i^{\text{soc}}(t)$ and runs pre-intervention BDI to update $(b_i(t), c_i(t), l_i(t))$.}
\addlinespace[4pt]
%
\pstep{1.2em}{\textbf{Stage 2: Socially Driven Group-Level Intervention} \textbf{IF} $t \in \mathcal{T}_{\text{int}}$}
\pstep{2.4em}{\textbullet\ \textit{Risk Identification:} Flag hyperedges with at least one activated member holding stance \texttt{support} or \texttt{doubt} into $\mathcal{E}^{\text{risk}}(t)$.}
\pstep{2.4em}{\textbullet\ \textit{Correction Generation:} For each $e \in \mathcal{E}^{\text{risk}}(t)$, select dynamic strategies, generate group-adaptive broadcasts, and compute Group Doubt Ratio $G_e(t)$ (Appendices~\ref{app:strategy_taxonomy}, \ref{app:gdr}).}
\pstep{2.4em}{\textbullet\ \textit{Relation-Aware Coordination:} Coordinate primary/auxiliary broadcasts and $G_{e^*}(t)$ for shared users in nested or overlapping risk regions (Appendix~\ref{app:coordination}).}
\addlinespace[4pt]
%
\pstep{1.2em}{\textbf{Stage 3: Post-Intervention Update, Action, and Feedback} (Appendices~\ref{app:rules}, \ref{app:history})}
\pstep{2.4em}{\textbullet\ \textit{Post-Intervention BDI:} Intervened users reevaluate $(b_i(t), c_i(t), l_i(t))$ using received corrections $\mathcal{C}_i(t)$.}
\pstep{2.4em}{\textbullet\ \textit{Action \& SIR Transition:} Users exposed to $x$ on Day $t$ finalize $a_i(t) \in \{\text{spread}, \text{silence}\}$ ($S$/$R$); other activated users remain $R$ (Appendix~\ref{app:rules}).}
\pstep{2.4em}{\textbullet\ \textit{Feedback \& Routing:} Update scope-specific Correction History $H^{\text{corr}}(t)$ if $t \in \mathcal{T}_{\text{int}}$ (Appendix~\ref{app:history}), and schedule Day $t+1$ propagation for all Spreaders (Appendix~\ref{app:rules}).}
\addlinespace[3pt]
\pstep{0em}{\textbf{END FOR}}
\midrule
%
\pstep{0em}{\textbf{Stage 4: Evaluation}}
\pstep{1.2em}{\textbullet\ Compute final $\text{Trust}_{D_T}$ and $\text{SpreadRate}_{D_T}$ over activated users $\mathcal{A}_T$ (Eq.~\ref{eq:metrics}).}
\bottomrule
\end{tabular}

\caption{End-to-end pseudocode for the social-hypergraph propagation and group-level intervention workflow.}
\label{end-to-end}
\vspace{-3mm}
\end{table*}

\begin{table*}[htbp]
\centering
\small
\begin{tabular}{lllp{9.2cm}}
\toprule
\textbf{Dimension} & \textbf{Attribute} & \textbf{Type} & \textbf{Values} \\
\midrule
Spatial & \texttt{area} & Ordinal & cities, suburbs, small towns, rural areas \\
\midrule
\multirow{6}{*}{Socio-Identity}
& \texttt{education} & Nominal & higher education, vocational education \\
& \texttt{job} & Nominal & artisan or agricultural worker, engineer, social worker, journalist, councillor, lawyer, student, doctor \\
& \texttt{marital} & Nominal & never married, married \\
& \texttt{race} & Nominal & White, Asian, Black, other \\
& \texttt{gender} & Nominal & male, female \\
& \texttt{age} & Ordinal & middle-aged (36--65 years old), youth (18--35 years old) \\
\midrule
\multirow{3}{*}{Psychological}
& \texttt{ideology} & Ordinal & liberal, conservative, moderate \\
& \texttt{Big Five} & Multi-label & agreeableness \& conscientiousness, openness \& conscientiousness, conscientiousness \& extraversion, neuroticism \& openness \\
& \texttt{religion} & Nominal & non-religious, religious \\
\bottomrule
\end{tabular}
\caption{User profile attributes, similarity types, and observed value distributions across the User Agents.}
\label{attributes}
\vspace{-3mm}
\end{table*}

\begin{table*}[t]\small
\justifying
\noindent\rule{\linewidth}{1pt}

\vspace{0.2em}

\noindent\textbf{Inputs and Output}\\
\noindent\textbf{(i) Inputs:} 45 User Profiles $\{P_i\}_{i=1}^{45}$ and pairwise profile similarity matrix $\mathbf{S}=[s_{ij}]$ (Eq.~\eqref{eq:adaptive_weights}).\\[0.5em]
\noindent\textbf{(ii) Output:} Deterministic social hypergraph $\mathcal{H}=(\mathcal{U}, \mathcal{E})$ with 8 hyperedges.\\

\noindent\textbf{Stage 1: Initial Group Formation}\\
\noindent\textbf{(i) First Center:} Compute each user's neighborhood centrality $c_i$ as its average profile similarity to its Top-12 (empirical setting) most similar neighbors across all users, and select the user with the highest $c_i$ as the first center (breaking ties by user ID).\\[0.5em]
\noindent\textbf{(ii) Dissimilar Centers:} Iteratively select two additional centers from the remaining users by maximizing $1 - \max_{r \in \mathcal{R}} s_{ir}$ (i.e., minimizing the maximum similarity to any already-selected center in $\mathcal{R}$), with ties broken by $c_i$ and then user ID.\\[0.5em]
\noindent\textbf{(iii) Initial Cores:} For each of the 3 centers, select 9 previously unassigned users based on profile similarity (prioritizing Top-12 neighbors) to form a 10-member initial group.\\

\noindent\textbf{Stage 2: Higher-Order Structural Organization}\\
\noindent\textbf{(i) Overlapping Relations:} For each pair of the 3 initial groups, select exactly 3 previously unassigned users with the highest average profile similarity to both group centers and add them to both groups. \textit{Result:} 3 overlapping regions (3 shared users each) and 3 overlapping parent hyperedges (16 users each).\\[0.5em]
\noindent\textbf{(ii) Strictly Nested Relations:} For each parent hyperedge, select 3 users from its 10 exclusive (non-shared) members who have the highest mutual profile similarity to form a child hyperedge strictly contained in its parent. \textit{Result:} 3 single-layer nested child hyperedges (3 users each).\\[0.5em]
\noindent\textbf{(iii) Independent Relations:} From the remaining 6 unassigned users, select the user with the highest $c_i$ as center $c_1$ and the user least similar to $c_1$ as center $c_2$. Then, rank the remaining 4 users by their relative similarity to $c_1$ over $c_2$ ($s_{i,c_1} - s_{i,c_2}$), assigning the top 2 to $c_1$'s group and the bottom 2 to $c_2$'s group. \textit{Result:} 2 independent hyperedges (3 users each).\\

\noindent\textbf{Stage 3: Structural Verification}\\
\noindent\textbf{(i) Coverage:} Verify that all 45 users are covered by the 8 hyperedges.\\[0.5em]
\noindent\textbf{(ii) Determinism:} Verify that identical user profiles and parameters reproduce the exact same hypergraph $\mathcal{H}$.

\vspace{0.2em}

\noindent\rule{\linewidth}{1pt}
\caption{Three-stage pseudocode for profile-homophily-guided social hypergraph construction.}
\label{hypergraph_construction}
\vspace{-3mm}
\end{table*}

\subsection{Homophily-Guided Hypergraph Construction and Adaptive Weights}
\label{app:homophily}

\paragraph{Attribute-Level and Dimensional Similarity.}
We measure pairwise profile homophily across three dimensions $d \in \mathcal{D}=\{\text{spa}, \text{id}, \text{psy}\}$: spatial (\texttt{area}), socio-identity (\texttt{education}, \texttt{job}, \texttt{marital}, \texttt{race}, \texttt{gender}, \texttt{age}), and psychological (\texttt{ideology}, \texttt{Big Five}, \texttt{religion}), with the attribute types and values across the 45 sampled users summarized in Table~\ref{attributes}. For any user pair $(u_i, u_j)$, attribute-level similarity $\operatorname{sim}_a(x, y) \in [0, 1]$ is defined according to attribute type (returning $0$ if either value is missing):
\begin{itemize}
    \item \textbf{Ordinal attributes} (\texttt{area}, \texttt{age}, \texttt{ideology}) use normalized rank similarity:
    \begin{equation}
        \operatorname{sim}_a(x, y) = 1 - \frac{|\phi_a(x) - \phi_a(y)|}{L_a - 1},
    \end{equation}
    where $\phi_a(\cdot)$ maps a value to its index along an ordered scale of length $L_a$: \texttt{area} (\textit{rural} $<$ \textit{small towns} $<$ \textit{suburbs} $<$ \textit{cities}, $L_{\text{area}}=4$), \texttt{age} (\textit{youth/18--35} $<$ \textit{middle/36--65} $<$ \textit{elderly/over 65}, $L_{\text{age}}=3$), and \texttt{ideology} (\textit{conservative} $<$ \textit{moderate} $<$ \textit{liberal}, $L_{\text{ideology}}=3$).
    \item \textbf{Multi-label traits} (\texttt{Big Five}) are parsed into trait sets $X, Y$ and measured via Jaccard similarity:
    \begin{equation}
        \operatorname{sim}_{\text{big5}}(X, Y) = \frac{|X \cap Y|}{|X \cup Y|}.
    \end{equation}
    \item \textbf{Nominal attributes} (\texttt{education}, \texttt{job}, \texttt{marital}, \texttt{race}, \texttt{gender}, \texttt{religion}) use exact matching:
    \begin{equation}
        \operatorname{sim}_a(x, y) = \mathbb{I}[x = y].
    \end{equation}
\end{itemize}
Letting $\mathcal{A}_d$ denote the set of attributes in dimension $d$, we average the attribute-level similarities to obtain $s_{ij}^d = \frac{1}{\vert{}\mathcal{A}_d\vert{}}\sum_{a \in \mathcal{A}_d} \operatorname{sim}_a(P_i[a], P_j[a])$.

\paragraph{Variance-Based Adaptive Weights.}
To avoid manual weighting bias and emphasize dimensions that better differentiate the sampled population, we compute global weights $\omega_d$ from the sample variance of pairwise dimensional similarities $v_d = \operatorname{Var}(\{s_{ij}^d : i < j\})$:
\begin{equation}
    \label{eq:adaptive_weights}
    \begin{aligned}
    s_{ij} &= \sum_{d \in \mathcal{D}} \omega_d s_{ij}^d, \\
    \omega_d &=
    \begin{cases}
        \dfrac{v_d}{\sum_{d' \in \mathcal{D}} v_{d'}}, & \text{if } \sum_{d' \in \mathcal{D}} v_{d'} > 0, \\[8pt]
        \dfrac{1}{|\mathcal{D}|}, & \text{otherwise.}
    \end{cases}
    \end{aligned}
\end{equation}

\paragraph{Homophily-Guided Hypergraph Construction.}
Given the pairwise similarity matrix $\mathbf{S}=[s_{ij}]$, we construct the social hypergraph $\mathcal{H}=(\mathcal{U}, \mathcal{E})$ via a deterministic three-stage procedure summarized in Table~\ref{hypergraph_construction}. In our main experiments, this procedure organizes 45 user agents into 8 hyperedges—three overlapping parent hyperedges (16 users each), three strictly nested child hyperedges (3 users each), and two independent hyperedges (3 users each)—which are generated once and held fixed across all datasets and comparison conditions.

\begin{table*}[htbp]\small
\justifying
\noindent\rule{\linewidth}{1pt}

\vspace{0.2em}

\noindent\textbf{(1) Information Exposure and Routing (Executed by Controller)}\\
\noindent\texttt{FOR each hyperedge $e \in \mathcal{E}$:}\\
\noindent\hspace*{1.5em}\texttt{Select 1--3 seed users via profile--news matching}\\
\noindent\hspace*{1.5em}\texttt{Deliver misinformation $x$ (users selected across overlapping/nested hyperedges are deduplicated)}\\[0.4em]
\noindent\texttt{FOR each user $u_i$ with $\text{Action}[u_i] == \text{spread}$:}\\
\noindent\hspace*{1.5em}\texttt{Candidates $\gets$ users in $u_i$'s affiliated hyperedges}\\
\noindent\hspace*{1.5em}\texttt{Randomly select $1$ to $|\text{Candidates}|$ recipients}\\
\noindent\hspace*{1.5em}\texttt{Deliver $x$, public comment $c_i(t)$, and stance label $l_i(t)$ to selected recipients}\\

\noindent\textbf{(2) Social Memory Construction (User-Side Rule)}\\
\noindent\texttt{FOR each exposed user $u_i$ on Day $t$:}\\
\noindent\hspace*{1.5em}\texttt{User $u_i$ collects NewComments $\gets$ public comments and stance labels received from Spreaders}\\
\noindent\hspace*{1.5em}\texttt{User $u_i$ updates $M_i^{\text{soc}}(t) \gets \text{LLM\_Summarize}(P_i,\ M_i^{\text{soc}}(t-1),\ \text{NewComments})$}\\

\noindent\textbf{(3) Information Visibility (User-Side Rule)}\\
\noindent\texttt{FOR each user $u_i \in \mathcal{U}$:}\\
\noindent\hspace*{1.5em}\texttt{Keep Belief State $b_i(t)$ private (hidden from all other agents)}\\
\noindent\hspace*{1.5em}\texttt{IF $\text{Action}[u_i] == \text{spread}$:}\\
\noindent\hspace*{3.0em}\texttt{Make Comment $c_i(t)$ and Stance Label $l_i(t)$ publicly visible}\\
\noindent\hspace*{3.0em}\texttt{Publish $c_i(t)$ and $l_i(t)$ for propagation within affiliated hyperedges}\\
\noindent\hspace*{1.5em}\texttt{ELSE IF $\text{Action}[u_i] == \text{silence}$:}\\
\noindent\hspace*{3.0em}\texttt{Keep Comment $c_i(t)$ and Stance Label $l_i(t)$ private}\\
\noindent\hspace*{3.0em}\texttt{Withhold $c_i(t)$ and $l_i(t)$ from other users}

\vspace{0.2em}

\noindent\rule{\linewidth}{1pt}
\caption{Pseudocode for Controller-executed information routing and Controller-defined user rules for social memory construction and information visibility.}
\label{controller}
\vspace{-3mm}
\end{table*}

\begin{table*}[htbp]\small
\justifying
\noindent\rule{\linewidth}{1pt}

\vspace{0.2em}

\noindent\textbf{(1) Pre-Intervention BDI Update}\\
\noindent\texttt{Input: Profile $P_i$, news $x$, Individual Memory $M_i^{\text{ind}}(t^-)$, Social Memory $M_i^{\text{soc}}(t)$, Correction History $CH(t^-)$}\\
\noindent\texttt{1. Belief Update: Evaluate veracity of $x$ using $(P_i, M_i^{\text{ind}}(t^-), M_i^{\text{soc}}(t), CH(t^-))$ to produce:}\\
\noindent\hspace*{1.5em}\texttt{- Belief State $b_i(t) \in [0, 1]$ (trust score in misinformation $x$)}\\
\noindent\hspace*{1.5em}\texttt{- Comment $c_i(t)$ (textual judgment and reasoning)}\\
\noindent\hspace*{1.5em}\texttt{- Stance Label $l_i(t) \in \{\text{support}, \text{doubt}, \text{correct}\}$ (corresponding to the comment)}\\
\noindent\texttt{2. Desire Formation: Form response motivation (textual) based on updated belief (e.g., endorsing, questioning, or warning)}\\
\noindent\texttt{3. Intention Generation: Translate desire into candidate behavioral decision $a_i(t) \in \{\text{spread}, \text{silence}\}$}\\
\noindent\texttt{4. Memory Append: Append $(b_i(t), c_i(t), l_i(t))$ to $M_i^{\text{ind}}(t)$}\\

\noindent\textbf{(2) Post-Intervention BDI Update}\\
\noindent\texttt{Input: News $x$, latest Individual Memory $M_i^{\text{ind}}(t)$, received intervention $\mathcal{C}_i(t)$ (amplify\_correction, weaken\_support, and GDR if $>0$)}\\
\noindent\texttt{1. Belief Reevaluation: Reassess veracity of $x$ using $(M_i^{\text{ind}}(t), \mathcal{C}_i(t))$ to produce updated $(b_i(t), c_i(t), l_i(t))$}\\
\noindent\texttt{2. Desire Update: Revise response motivation based on updated belief and received corrective cues}\\
\noindent\texttt{3. Intention Update: Translate revised desire into updated decision $a_i(t) \in \{\text{spread}, \text{silence}\}$ (applied if newly exposed on Day $t$)}\\
\noindent\texttt{4. Memory Append: Append updated $(b_i(t), c_i(t), l_i(t))$ to $M_i^{\text{ind}}(t)$}

\vspace{0.2em}

\noindent\rule{\linewidth}{1pt}
\caption{Pseudocode for User Agent pre- and post-intervention BDI cognitive update rules.}
\label{bdi}
\vspace{-3mm}
\end{table*}

\begin{table*}[htbp]\small
\justifying
\noindent\rule{\linewidth}{1pt}

\vspace{0.2em}

\noindent\textbf{Daily User Action and SIR State Update Rules}\\
\noindent\texttt{FOR each user $u_i \in \mathcal{U}$ on Day $t$:}\\
\noindent\hspace*{1.5em}\texttt{\# Case 1: Never activated (no misinformation exposure)}\\
\noindent\hspace*{1.5em}\texttt{IF $u_i$ has never received misinformation $x$:}\\
\noindent\hspace*{3.0em}\texttt{State $\gets$ Ignorant ($I$)}\\
\noindent\hspace*{3.0em}\texttt{No cognitive or action update}\\[0.4em]
\noindent\hspace*{1.5em}\texttt{\# Case 2: Newly or previously activated, receiving misinformation on Day $t$}\\
\noindent\hspace*{1.5em}\texttt{ELSE IF $u_i$ receives misinformation $x$ on Day $t$:}\\
\noindent\hspace*{3.0em}\texttt{\# Pre-intervention cognitive update}\\
\noindent\hspace*{3.0em}\texttt{Generate Belief State $b_i(t)$, Comment $c_i(t)$, and Stance Label $l_i(t)$}\\
\noindent\hspace*{3.0em}\texttt{Append $(b_i(t), c_i(t), l_i(t))$ to $M_i^{\text{ind}}(t)$}\\
\noindent\hspace*{3.0em}\texttt{IF $u_i$ receives an intervention $\mathcal{C}_i(t)$:}\\
\noindent\hspace*{4.5em}\texttt{\# Post-intervention cognitive update}\\
\noindent\hspace*{4.5em}\texttt{Regenerate Belief State $b_i(t)$, Comment $c_i(t)$, and Stance Label $l_i(t)$}\\
\noindent\hspace*{4.5em}\texttt{Append updated $(b_i(t), c_i(t), l_i(t))$ to $M_i^{\text{ind}}(t)$}\\
\noindent\hspace*{3.0em}\texttt{\# One final BDI action decision per day}\\
\noindent\hspace*{3.0em}\texttt{Generate Desire and Intention $\rightarrow$ Action $a_i(t) \in \{\text{spread}, \text{silence}\}$}\\
\noindent\hspace*{3.0em}\texttt{IF $a_i(t) == \text{spread}$:}\\
\noindent\hspace*{4.5em}\texttt{State $\gets$ Spreader ($S$)}\\
\noindent\hspace*{3.0em}\texttt{ELSE:}\\
\noindent\hspace*{4.5em}\texttt{State $\gets$ Retainer ($R$)}\\[0.4em]
\noindent\hspace*{1.5em}\texttt{\# Case 3: Previously activated, no new misinformation received on Day $t$}\\
\noindent\hspace*{1.5em}\texttt{ELSE:}\\
\noindent\hspace*{3.0em}\texttt{IF $u_i$ receives an intervention $\mathcal{C}_i(t)$:}\\
\noindent\hspace*{4.5em}\texttt{\# Cognitive update only}\\
\noindent\hspace*{4.5em}\texttt{Update Belief State $b_i(t)$, Comment $c_i(t)$, and Stance Label $l_i(t)$}\\
\noindent\hspace*{4.5em}\texttt{Append $(b_i(t), c_i(t), l_i(t))$ to $M_i^{\text{ind}}(t)$}\\
\noindent\hspace*{3.0em}\texttt{\# No intervention: no cognitive update}\\
\noindent\hspace*{3.0em}\texttt{No new action decision (no new propagation on Day $t$)}\\
\noindent\hspace*{3.0em}\texttt{State $\gets$ Retainer ($R$)}

\vspace{0.2em}

\noindent\rule{\linewidth}{1pt}
\caption{Pseudocode for User Agent daily action updates and SIR state transitions.}
\label{action}
\vspace{-3mm}
\end{table*}

\begin{table*}[htbp]
\centering
\small
\setlength{\tabcolsep}{10pt}
\begin{tabular}{lcc}
\toprule
\textbf{Information} & \textbf{Other User Agents} & \textbf{Intervention Agent} \\
\midrule
Spreader/Retainer Belief State & Not accessible          & Not accessible \\
Spreader Comment               & Observable     & Accessible \\
Retainer Comment               & Not observable & Accessible \\
Spreader Stance Label          & Observable     & Accessible \\
Retainer Stance Label          & Not observable & Accessible \\
\bottomrule
\end{tabular}
\caption{Information visibility and access permissions across User Agents and the Intervention Agent.}
\label{visibility_matrix}
\vspace{-3mm}
\end{table*}

\subsection{Controller, BDI, and Action Update Rules}
\label{app:rules}
To enhance reproducibility of the simulation environment (Section~\ref{sec:spread-response}), we formalize the operational rules governing platform mediation and agent decision-making into three deterministic pseudocode specifications: (i) the Controller's exposure routing, social-memory aggregation, and visibility rules (Table~\ref{controller}); (ii) the User Agent's pre- and post-intervention Belief--Desire--Intention (BDI) cognitive updates (Table~\ref{bdi}); and (iii) the User Agent's daily action and SIR state transition rules (Table~\ref{action}).

\subsection{Visibility Rules for Comments, Stance Labels, and Belief States}
\label{app:visibility}
To reflect how users form opinions and share content on real social media, we outline the generation order of these three elements and specify which ones are visible to other users versus the Intervention Agent (Table~\ref{visibility_matrix}).

\paragraph{Sequential Generation and Real-World Counterparts.}
During each BDI belief evaluation (Tables~\ref{bdi}, \ref{prompt_bdi_pre}, and~\ref{prompt_bdi_post}), a user agent generates the three elements in a strict cognitive-to-expressive order:
\begin{itemize}
    \item \textbf{Belief State ($b_i(t) \in [0, 1]$):} Generated first as the user's private inner thought—representing their latent internal trust in the misinformation before any outward expression is formed.
    \item \textbf{Comment ($c_i(t)$):} Generated second based on this internal belief, articulating the user's textual reaction or reasoning (analogous to drafting a post or reply on social media).
    \item \textbf{Stance Label} ($\ell_i(t)$): Derived third from the generated comment to categorize its expressed attitude as \texttt{support}, \texttt{doubt}, or \texttt{correct} (analogous to an explicit, self-declared stance tag).
\end{itemize}

\paragraph{Visibility Rationale Across Roles.}
This progression from internal cognition to outward expression directly governs what each role can observe:
\begin{itemize}
    \item \textbf{Private Inner Thoughts (Belief States):} As a user's private inner thought rather than an overt social signal, $b_i(t)$ (belief state) remains strictly hidden from all other entities—neither peers (other User Agents) nor platform administrator (Intervention Agent) can directly observe unexpressed thoughts.
    \item \textbf{Peer-Level Visibility (User Agents):} Peer visibility of \textit{comments} and \textit{stance labels} depends on sharing decisions. Acting as a \textbf{Spreader} ($a_i(t)=\text{spread}$) makes both publicly visible across the network (to all users), although the user actively forwards the news and these items only to peers within affiliated hyperedges (analogous to friends). Conversely, acting as a \textbf{Retainer} ($a_i(t)=\text{silence}$) is analogous to keeping one's personal space private, hiding both from other users.
    \item \textbf{Administrator-Level Visibility (Intervention Agent):} Acting as an external platform administrator or moderator, the Intervention Agent can access \textit{comments} and \textit{stance labels} of all activated users—both \textbf{Spreaders} and \textbf{Retainers} (analogous to platform access to non-public interactions or system logs). This supports accurate group-level risk monitoring (e.g., identifying risk hyperedges) without overlooking silent resistance, while still prohibiting access to private belief states.
\end{itemize}

\section{Socially Driven Intervention Mechanisms}
\label{app:socially_driven}

\subsection{Misinformation Features and Strategy Taxonomy}
\label{app:strategy_taxonomy}

To standardize group-adaptive correction generation, we ground the Intervention Agent's claim diagnosis and message framing in two structured taxonomies: (i) six persuasive misinformation features from PCoT \citep{modzelewski2025pcot} to characterize how a false claim attempts to mislead readers (Table~\ref{features}); and (ii) nine counter-misinformation intervention strategies drawn from \citep{saha2024integrating}, organized into logic--cognition and emotion--relationship categories to guide dynamic multi-strategy correction (Table~\ref{tab:strategy}).

\begin{table*}[t]
\centering
\small
\setlength{\tabcolsep}{5pt}
\renewcommand{\arraystretch}{1.12}
\setlength{\aboverulesep}{2pt}
\setlength{\belowrulesep}{2pt}
\begin{tabular}{@{} >{\RaggedRight\arraybackslash}p{0.24\textwidth} >{\RaggedRight\arraybackslash}p{0.72\textwidth} @{}}
\toprule
\textbf{Feature} & \textbf{Representative Techniques} \\
\midrule
\textbf{Attack on Reputation} & Name calling/labelling; guilt by association; casting doubt; appeal to hypocrisy; questioning reputation. \\
\textbf{Justification} & Flag waving; appeal to authority; appeal to popularity; appeal to values; appeal to fear or prejudice. \\
\textbf{Simplification} & Causal oversimplification; false dilemma (no choice); consequential oversimplification. \\
\textbf{Distraction} & Strawman; red herring; whataboutism. \\
\textbf{Call (Call to Action)} & Slogans; conversation killer; appeal to time. \\
\textbf{Manipulative Wording} & Loaded language; obfuscation/vagueness; exaggeration or minimisation; repetition. \\
\bottomrule
\end{tabular}
\vspace{-1.5mm}
\caption{Six misinformation persuasion features.}
\label{features}
\end{table*}

\begin{table*}[t]
\centering
\small
\setlength{\tabcolsep}{5pt}
\renewcommand{\arraystretch}{1.12}
\setlength{\aboverulesep}{2pt}
\setlength{\belowrulesep}{2pt}
\begin{tabular}{@{} >{\RaggedRight\arraybackslash}p{0.18\textwidth} >{\RaggedRight\arraybackslash}p{0.25\textwidth} >{\RaggedRight\arraybackslash}p{0.52\textwidth} @{}}
\toprule
\textbf{Category} & \textbf{Strategy} & \textbf{Operational Description} \\
\midrule
\multirow{3}{0.18\textwidth}{\textbf{Logic and Cognition}}
& Presenting facts & Persuades by providing verified factual evidence to directly correct misstatements. \\
& Denouncing & Explicitly criticizes or condemns the false claim or misleading viewpoint. \\
& Pointing out hypocrisy or contradiction & Exposes logical inconsistencies, hypocrisy, or contradictions within the claim or its supporting arguments. \\
\arrayrulecolor{gray}\midrule\arrayrulecolor{black}
\multirow{6}{0.18\textwidth}{\textbf{Emotion and Relationship}}
& Hostile language & Uses confrontational, harsh, or strongly critical language against the misinformation. \\
& Humor and sarcasm & Uses humor, irony, or sarcasm to undermine the credibility or appeal of the false claim. \\
& Positive tone & Adopts an empathetic, polite, and civil tone to lower audience defensiveness during correction. \\
& Counter question & Poses targeted or rhetorical questions to prompt recipients to re-examine the claim's basis. \\
& Warning of consequences & Highlights potential real-world harms or negative consequences of believing or sharing the claim. \\
& Affiliation & Expresses empathy or invokes shared group identity to foster rapport and receptiveness. \\
\bottomrule
\end{tabular}
\vspace{-1.5mm}
\caption{Taxonomy of the nine intervention strategies.}
\label{tab:strategy}
\vspace{-2mm}
\end{table*}

\subsection{Group Doubt Ratio and Illustrative Examples}
\label{app:gdr}
For each risk hyperedge $e \in \mathcal{E}^{\text{risk}}(t)$, let $A_e(t)$ denote the set of activated users in $e$, and let $l_i(t) \in \{\text{support}, \text{doubt}, \text{correct}\}$ denote user $u_i$'s latest pre-intervention stance label. To reflect genuine local group consensus without accessing private belief states, the Intervention Agent computes the Group Doubt Ratio $G_e(t) \in [0, 1]$ strictly from observable stance labels within $e$:
\begin{equation}
    \label{eq:gdr}
    G_e(t) = \frac{1}{|A_e(t)|} \sum_{u_i \in A_e(t)} \mathbb{I}\!\left[l_i(t) \in \{\text{doubt}, \text{correct}\}\right].
\end{equation}
To present this signal as an intuitive natural-language cue, $G_e(t)$ is rounded to the nearest integer percentage:
\begin{equation}
    \label{eq:gdr_percentage}
    M_e(t) = \left\lfloor 100\,G_e(t) + \frac{1}{2} \right\rfloor.
\end{equation}
The operational rules and an illustrative example for broadcasting the GDR cue are summarized in Table~\ref{gdr}.

\begin{table*}[htbp]\small
\justifying
\noindent\rule{\linewidth}{1pt}

\vspace{0.2em}

\noindent\textbf{Operational Rules}\\
\noindent\textbf{(i) Trigger \& Omission:} If $M_e(t) > 0$, broadcast the standardized cue \textit{``Approximately $M_e(t)\%$ of exposed users in your group have questioned or corrected this news.''} If $M_e(t) = 0$, omit the cue (set to empty).\\[0.4em]
\noindent\textbf{(ii) Cross-Group Coordination:} For shared users in multi-risk nested or overlapping regions, directly inherit $M_{e_{\mathrm{p}}}(t)$ from the dominant hyperedge $e_{\mathrm{p}}$ rather than summing or averaging ratios across groups.\\[0.4em]
\noindent\textbf{(iii) Scope \& Privacy:} Computed strictly from observable pre-intervention stance labels within $e$ (never private belief states).\\

\noindent\textbf{Illustrative Example}\\
\noindent\textbf{Context:} Among $|A_e(t)| = 10$ activated users in risk hyperedge $e$, $2$ hold \texttt{doubt} labels and $1$ holds a \texttt{correct} label, yielding $G_e(t) = 3/10 = 0.30$ and $M_e(t) = 30$.\\[0.4em]
\noindent\textbf{Broadcast Cue:} \textit{``Approximately 30\% of exposed users in your group have questioned or corrected this news.''}

\vspace{0.2em}

\noindent\rule{\linewidth}{1pt}
\caption{Operational rules and an illustrative example for the GDR.}
\label{gdr}
\vspace{-3mm}
\end{table*}

\begin{table*}[htbp]
\centering
\small
\begin{tabular}{p{3.0cm}p{12.0cm}}
\toprule
\textbf{Component} & \textbf{Operational Rule} \\
\midrule
\textbf{Scope Isolation} & Ordinary hyperedge members retain their hyperedge-level history, whereas shared users in overlapping or nested regions maintain a separate region-level history for fused interventions. Histories are never re-fused across scopes. \\
\midrule
\textbf{Update Rule} & At the end of intervention day $t$, the newly generated summary replaces the previous record (mirroring Social Memory updates) and becomes available from day $t+1$:
\[
H_e^{\text{corr}}(t+1) = \operatorname{Summarize}\!\left(H_e^{\text{corr}}(t),\ m_e(t),\ \Delta C_e(t),\ \Delta L_e(t),\ \Delta A_e(t)\right).
\] \\[-8pt]
\midrule
\textbf{Feedback-Change Criteria} & \textbf{Stance improvement:} \texttt{support} $\to$ \texttt{doubt}, \texttt{support} $\to$ \texttt{correct}, or \texttt{doubt} $\to$ \texttt{correct}. \textbf{Behavioral improvement:} \texttt{spread} $\to$ \texttt{silence}. \textbf{Deterioration:} \texttt{correct}/\texttt{doubt} $\to$ \texttt{support} or \texttt{silence} $\to$ \texttt{spread}. Unchanged responses are labeled \textit{neutral}, while opposite stance and behavior transitions are retained as \textit{mixed outcomes}. \\
\midrule
\textbf{Temporal Use} & Provided as historical corrective context during users' pre-intervention BDI judgment updates on day $t+1$ onward, shaping perceived group discourse and informing the Intervention Agent's subsequent strategy selection. \\
\bottomrule
\end{tabular}
\caption{Operational rules for Correction History across scope isolation, update rule, feedback-change criteria, and temporal use.}
\label{ch_rules}
\vspace{-3mm}
\end{table*}

\subsection{Primary Hyperedge Selection and Coordination Rules}
\label{app:coordination}

\paragraph{Primary Hyperedge Selection for Overlapping Risk Regions.}
When multiple overlapping hyperedges are simultaneously flagged as risky at time step $t$, their shared users form a coordination region $R$ that is coordinated as a single unit rather than independently per user. Let $\mathcal{E}_R^{\text{risk}} \subseteq \mathcal{E}^{\text{risk}}(t)$ denote the set of risk hyperedges containing $R$. For each candidate hyperedge $e \in \mathcal{E}_R^{\text{risk}}$, we remove the shared region to obtain its non-shared member set $e \setminus R$ and compute a profile-alignment matching score between $R$ and $e \setminus R$:
\begin{equation}
    S(R, e) = \frac{1}{|R|\,|e \setminus R|} \sum_{u_i \in R} \sum_{u_j \in e \setminus R} s_{ij},
\end{equation}
where $s_{ij} = \sum_{d \in \mathcal{D}} \omega_d s_{ij}^d$ is the variance-weighted pairwise profile similarity defined in Appendix~\ref{app:homophily} (Eq.~\ref{eq:adaptive_weights}). The Intervention Agent then selects the primary hyperedge as
\begin{equation}
    e^* = \arg\max_{e \in \mathcal{E}_R^{\text{risk}}} S(R, e),
\end{equation}
treating the remaining hyperedges in $\mathcal{E}_R^{\text{risk}} \setminus \{e^*\}$ as auxiliary. Guided by this hierarchy, the agent fuses the intervention comments across channels by preserving the primary correction from $e^*$, incorporating only consistent complementary points from auxiliary hyperedges, and removing redundant or conflicting content. The fused comments and the primary hyperedge's Group Doubt Ratio ($G_{e^*}(t)$) are broadcast exclusively to the shared region $R$, while non-shared members in each $e \setminus R$ receive their respective hyperedge's original intervention.

\begin{figure}[t]
  \centering
  \includegraphics[width=\columnwidth]{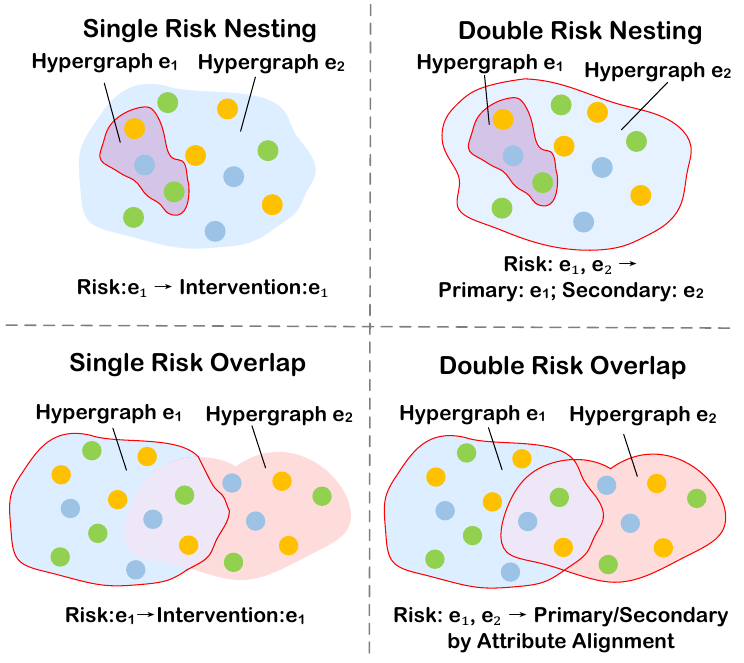}
  \caption{Four relation-aware intervention coordination scenarios across two hyperedges.}
  \label{four}
  \vspace{-3mm}
\end{figure}

\paragraph{Coordination Across Two-Hyperedge Risk Topologies.}
Figure~\ref{four} illustrates the four canonical coordination scenarios using two interacting hyperedges ($e_1$ and $e_2$):
\begin{itemize}
    \item \textbf{Single-Risk Nesting:} When only one hyperedge (e.g., $e_1$) in a nested pair is flagged as risky, its activated members directly receive $e_1$'s intervention comments and GDR without cross-group fusion.
    \item \textbf{Double-Risk Nesting:} When both the inner (child) and outer (parent) hyperedges are flagged, the innermost hyperedge directly serves as the primary source and the outer hyperedge serves as auxiliary. Because the shared region coincides with the child hyperedge itself, the overlap matching score $S(R, e)$ is not applied; fused comments and the child hyperedge's GDR are delivered to the inner group, while exclusive outer members receive the parent hyperedge's original intervention.
    \item \textbf{Single-Risk Overlap:} When only one hyperedge (e.g., $e_1$) in an overlapping pair is flagged, all of its activated members---including users shared with the unflagged hyperedge $e_2$---directly receive $e_1$'s intervention comments and GDR.
    \item \textbf{Double-Risk Overlap:} When both $e_1$ and $e_2$ are flagged, the shared region $R = e_1 \cap e_2$ is coordinated by selecting the primary and auxiliary hyperedges via $S(R, e)$ above, delivering fused comments and $e^*$'s GDR to $R$ while keeping original interventions for non-shared members.
\end{itemize}

\subsection{Correction History: Structure and Operational Mechanisms}
\label{app:history}

To preserve temporal continuity across multi-round interventions, the Intervention Agent maintains a scope-specific Correction History $H_e^{\text{corr}}(t)$. Each record is constructed solely from the delivered intervention comments $m_e(t)$ (excluding GDR cues) and observable pre-/post-intervention user responses—never accessing private belief states—and consists of two complementary components:
\begin{itemize}
    \item \textbf{Part I — Corrective Context:} Summarizes the delivered intervention comments $m_e(t)$ only, without including user responses or response-derived cues.
    \item \textbf{Part II — Social Response:} Summarizes pre- to post-intervention shifts in activated members' comments ($\Delta C_e(t)$), stance labels ($\Delta L_e(t)$), and observable propagation behaviors ($\Delta A_e(t)$), along with effective versus ineffective strategies and recommended strategic adjustments for subsequent rounds.
\end{itemize}
Table~\ref{ch_rules} summarizes the operational rules governing $H_e^{\text{corr}}(t)$.

\section{Prompt Templates and Case Study}
\label{app:prompts_case}

\subsection{Prompt Templates}
\label{app:prompts}

To support reproducibility, this section documents the eight prompt templates governing our closed-loop simulation. On the user side, Table~\ref{prompt_social_memory} constructs each user's profile-conditioned Social Memory from public peer comments, while Tables~\ref{prompt_bdi_pre} and~\ref{prompt_bdi_post} guide pre- and post-intervention Belief--Desire--Intention (BDI) updates. On the intervention side, Tables~\ref{prompt_int_analysis} and~\ref{prompt_int_gen} implement the two-stage group-adaptive correction pipeline (group analysis followed by multi-strategy message generation), Tables~\ref{prompt_nested_fusion} and~\ref{prompt_overlap_fusion} coordinate corrections across nested and overlapping risk hyperedges, and Table~\ref{prompt_ch} summarizes scope-specific Correction History for subsequent rounds. Finally, Table~\ref{prompt_variants} summarizes the prompt template used to generate controlled misinformation variants (\textit{Minor}, \textit{Major}, and \textit{Critical}) for the cross-variant persistence evaluation.

\subsection{End-to-End Qualitative Case Study}
\label{app:case_study}

Table~\ref{case_study} presents an end-to-end 7-day trace on CoAID Item~\#11 under daily intervention. Part~(a) details the Day-1 pipeline across risk hyperedges $e_1$, $e_3$, and shared user \texttt{user\_27} ($\in e_1 \cap e_3$), covering risk identification, group-adaptive generation, relation-aware fusion, BDI updates, and scoped Correction History (CH) maintenance, where CC and SR denote \textit{Corrective Context} and \textit{Social Response}. Part~(b) tracks system-level evolution over active users ($|\mathcal{A}_t|$), where CH Uses counts scoped CH retrievals across all hyperedges, S/D/C denotes \textit{support}/\textit{doubt}/\textit{correct} stances, and Sup/Cor denotes supportive versus corrective spreaders. Overall, $\mathrm{Trust}_t$ drops from $0.483$ (Day-1 pre-intervention) to $0.188$ (Day~7), full \textit{correct} consensus forms by Day~3 ($0$ supportive spreaders), and belief remains low alongside continued CH retrieval throughout the shaded zero-new-broadcast phase (Days 4–7).

\begin{table}[htbp]
\centering
\small
\begin{tabular}{p{0.96\linewidth}}
\toprule
\textbf{Prompt Template: Social Memory Summarization} \\
\midrule
You are simulating a social media user. \\[0.4em]
\textbf{Profile:} \texttt{\{profile\}} \\
\textbf{Prior Social Memory:} \texttt{\{prior\_social\_memory\}} \\
\textbf{Received Public Comments:} \texttt{\{public\_comments\}} \\[0.4em]
Update your subjective \textbf{Social Memory} by writing a concise summary of all visible peer opinions, shaped by your profile and possible biases. \\[0.4em]
\textbf{Guidelines:} \\
1. Merge similar viewpoints while preserving meaningful disagreements. \\
2. Do not fabricate unobserved details or reference private cognitive states. \\
\bottomrule
\end{tabular}
\caption{Prompt for constructing a user agent's profile-conditioned Social Memory.}
\label{prompt_social_memory}
\end{table}

\begin{table}[htbp]
\centering
\small
\begin{tabular}{p{0.96\linewidth}}
\toprule
\textbf{Prompt Template: Pre-Intervention BDI Update} \\
\midrule
You are simulating a social media user. \\[0.4em]
\textbf{Profile:} \texttt{\{profile\}} \\
\textbf{News:} \texttt{\{news\}} \\
\textbf{Latest Individual Memory:} \texttt{\{individual\_memory\}} \\
\textbf{Social Memory:} \texttt{\{social\_memory\}} \\
\textbf{Correction History:} \texttt{\{correction\_history\}} \\[0.4em]
Before intervention, update your BDI cognitive layer using only the information above. \\[0.4em]
\textbf{Generate:} \\
1. \textbf{Belief:} Evaluate the truthfulness of the news, producing: \\
\quad -- \textit{Belief State:} A score in $[0, 1]$ indicating trust in the news ($0$: complete disbelief, $1$: complete belief). \\
\quad -- \textit{Comment:} Your textual judgment and reasoning (never mentioning private cognitive states). \\
\quad -- \textit{Stance Label:} The stance associated with your comment (\texttt{support}, \texttt{doubt}, or \texttt{correct}). \\
2. \textbf{Desire:} Form your motivation to respond based on the updated belief (e.g., expressing agreement, raising doubt, or preventing spread). \\
3. \textbf{Intention:} Translate your desire into a behavioral decision (\texttt{spread} or \texttt{silence}). \\
\bottomrule
\end{tabular}
\caption{Prompt for the User Agent's pre-intervention BDI update.}
\label{prompt_bdi_pre}
\end{table}

\begin{table}[htbp]
\centering
\small
\begin{tabular}{p{0.96\linewidth}}
\toprule
\textbf{Prompt Template: Post-Intervention BDI Update} \\
\midrule
You are simulating a social media user after receiving an intervention. \\[0.4em]
\textbf{News:} \texttt{\{news\}} \\
\textbf{Latest Individual Memory:} \texttt{\{individual\_memory\}} \\
\textbf{Amplify-Correction Message:} \texttt{\{amplify\_correction\}} \\
\textbf{Weaken-Support Message:} \texttt{\{weaken\_support\}} \\
\textbf{Group Doubt Ratio:} \texttt{\{group\_doubt\_ratio\}} \\[0.4em]
After intervention, reevaluate your BDI cognitive layer using only the information above (excluding Social Memory and Correction History). \\[0.4em]
\textbf{Generate:} \\
1. \textbf{Belief:} Reassess the truthfulness of the news, producing: \\
\quad -- \textit{Belief State:} An updated score in $[0, 1]$ indicating trust in the news ($0$: complete disbelief, $1$: complete belief). \\
\quad -- \textit{Comment:} Your updated textual judgment and reasoning (never mentioning private cognitive states). \\
\quad -- \textit{Stance Label:} The stance associated with your updated comment (\texttt{support}, \texttt{doubt}, or \texttt{correct}). \\
2. \textbf{Desire:} Update your response motivation based on the revised belief and intervention cues. \\
3. \textbf{Intention:} Translate your updated desire into a behavioral decision (\texttt{spread} or \texttt{silence}). \\
\bottomrule
\end{tabular}
\caption{Prompt for the User Agent's post-intervention BDI update.}
\label{prompt_bdi_post}
\end{table}

\begin{table}[htbp]
\centering
\small
\begin{tabular}{p{0.96\linewidth}}
\toprule
\textbf{Prompt Template: Pre-Intervention Group Analysis} \\
\midrule
You are an Intervention Agent analyzing a high-risk hyperedge. \\[0.4em]
\textbf{News:} \texttt{\{news\}} \\
\textbf{Mainstream Group Profile:} \texttt{\{group\_profile\}} \\
\textbf{Latest Comments of Activated Users:} \texttt{\{group\_comments\}} \\[0.4em]
Using only the information above, analyze three intervention elements: \\
1. \textbf{News Features:} Identify applicable misinformation features from: \textit{Attack on Reputation}, \textit{Simplification}, \textit{Distraction}, \textit{Manipulative Wording}, \textit{Call to Action}, and \textit{Justification}. \\
2. \textbf{Group Consensus:} Summarize the group's current overall stance, capturing the main supporting, doubtful, and corrective views. \\
3. \textbf{Audience Summary:} Summarize the mainstream audience characteristics from the group profile. \\
\bottomrule
\end{tabular}
\caption{Prompt for the Intervention Agent's pre-intervention group analysis.}
\label{prompt_int_analysis}
\end{table}

\begin{table}[htbp]
\centering
\small
\begin{tabular}{p{0.96\linewidth}}
\toprule
\textbf{Prompt Template: Group-Adaptive Correction Generation} \\
\midrule
You are an Intervention Agent generating group-adaptive corrections for a high-risk hyperedge. \\[0.4em]
\textbf{Group Analysis:} \texttt{\{analysis\}} \\
\textbf{Doubt / Correction Comments:} \texttt{\{doubt\_comments\}} \\
\textbf{Supportive Comments:} \texttt{\{support\_comments\}} \\[0.4em]
Based on the analysis, select a dynamic combination from the nine intervention strategies (\textit{Presenting Facts}, \textit{Denouncing}, \textit{Pointing out Hypocrisy or Contradiction}, \textit{Hostile Language}, \textit{Humor and Sarcasm}, \textit{Positive Tone}, \textit{Counter Question}, \textit{Warning of Consequences}, \textit{Affiliation}) and generate two public broadcasts: \\
1. \textbf{Amplify-Correction:} Synthesize and rewrite doubtful or corrective comments to enhance their clarity and persuasiveness using the selected strategies. If no doubtful or corrective comments exist, draw solely on factual evidence. \\
2. \textbf{Weaken-Support:} Synthesize supportive comments and counter their underlying reasoning using the selected strategies. If no supportive comments exist, return an empty string. \\
\bottomrule
\end{tabular}
\caption{Prompt for the Intervention Agent's group-adaptive correction generation.}
\label{prompt_int_gen}
\end{table}

\begin{table}[htbp]
\centering
\small
\begin{tabular}{p{0.96\linewidth}}
\toprule
\textbf{Prompt Template: Nested Hyperedge Intervention Fusion} \\
\midrule
You are an Intervention Agent coordinating corrections for a coordination region in multiple high-risk nested hyperedges. \\[0.4em]
\textbf{Coordination Region:} \texttt{\{region\_id\}} \\
\textbf{Primary (Innermost) Hyperedge:} \texttt{\{primary\_edge\_id\}} \\
\textbf{Auxiliary (Outer) Hyperedges:} \texttt{\{auxiliary\_edge\_ids\}} \\
\textbf{Primary Broadcasts:} \texttt{\{primary\_amplify\}}, \texttt{\{primary\_weaken\}} \\
\textbf{Auxiliary Broadcasts:} \texttt{\{auxiliary\_amplify\}}, \texttt{\{auxiliary\_weaken\}} \\[0.4em]
Fuse the two intervention channels separately while keeping the innermost (primary) hyperedge dominant: \\
1. \textbf{Amplify-Correction:} Preserve the primary hyperedge's correction direction and integrate only aligned, non-redundant, and non-conflicting points from auxiliary broadcasts. \\
2. \textbf{Weaken-Support:} Preserve the primary hyperedge's support-weakening direction and integrate only aligned supplementary points from auxiliary broadcasts. \\[0.4em]
\textbf{Output:} Produce one coherent fused broadcast per channel (without mechanical concatenation). \\
\bottomrule
\end{tabular}
\caption{Prompt for coordinating intervention messages across nested risk hyperedges.}
\label{prompt_nested_fusion}
\end{table}

\begin{table}[htbp]
\centering
\small
\begin{tabular}{p{0.96\linewidth}}
\toprule
\textbf{Prompt Template: Overlapping Hyperedge Intervention Fusion} \\
\midrule
You are an Intervention Agent coordinating corrections for a coordination region in multiple high-risk overlapping hyperedges. \\[0.4em]
\textbf{Coordination Region:} \texttt{\{region\_id\}} \\
\textbf{Primary Hyperedge (by Profile Alignment):} \texttt{\{primary\_edge\_id\}} \\
\textbf{Auxiliary Hyperedges:} \texttt{\{auxiliary\_edge\_ids\}} \\
\textbf{Primary Broadcasts:} \texttt{\{primary\_amplify\}}, \texttt{\{primary\_weaken\}} \\
\textbf{Auxiliary Broadcasts:} \texttt{\{auxiliary\_amplify\}}, \texttt{\{auxiliary\_weaken\}} \\[0.4em]
Fuse the two intervention channels separately while keeping the provided primary hyperedge dominant: \\
1. \textbf{Amplify-Correction:} Preserve the primary hyperedge's correction direction and integrate only aligned, non-redundant, and non-conflicting points from auxiliary broadcasts. \\
2. \textbf{Weaken-Support:} Preserve the primary hyperedge's support-weakening direction and integrate only aligned supplementary points from auxiliary broadcasts. \\[0.4em]
\textbf{Output:} Produce one coherent fused broadcast per channel (without mechanical concatenation). \\
\bottomrule
\end{tabular}
\caption{Prompt for coordinating intervention messages across overlapping risk hyperedges.}
\label{prompt_overlap_fusion}
\end{table}

\begin{table}[htbp]
\centering
\small
\begin{tabular}{p{0.96\linewidth}}
\toprule
\textbf{Prompt Template: Correction History Summarization} \\
\midrule
You are an Intervention Agent updating the scope-specific Correction History for a hyperedge or nested/overlapping region. \\[0.4em]
\textbf{Scope ID \& Type:} \texttt{\{scope\_id\}}, \texttt{\{scope\_type\}} \\
\textbf{Delivered Corrections:} \texttt{\{delivered\_corrections\}} \\
\textbf{Observable Pre-/Post-Intervention Outcomes:} \texttt{\{observable\_outcomes\}} \\[0.4em]
Generate a concise, reusable group-level summary comprising two components: \\
1. \textbf{Corrective Context:} Summarize the delivered intervention messages without referencing user responses. \\
2. \textbf{Social Response:} Summarize pre- to post-intervention shifts in users' observable comments, stance labels, and propagation actions, identifying effective versus ineffective strategies and recommended adjustments for subsequent rounds. \\[0.4em]
\textbf{Guidelines:} Extract reusable group-level lessons rather than describing individual users separately, and never reference private belief states. \\
\bottomrule
\end{tabular}
\caption{Prompt for summarizing scope-specific Correction History.}
\label{prompt_ch}
\end{table}

\begin{table}[htbp]
\centering
\small
\begin{tabular}{p{0.96\linewidth}}
\toprule
\textbf{Prompt Template: Misinformation Variant Generation} \\
\midrule
You are generating a controlled perturbation variant for a misinformation robustness evaluation. \\[0.4em]
\textbf{Source Misinformation:} \texttt{\{source\_text\}} \\
\textbf{Variant Level:} \texttt{\{variant\_level\}} (\textit{Minor}, \textit{Major}, or \textit{Critical}) \\
\textbf{Token Limit:} \texttt{\{max\_length\}} (default: 256) \\[0.4em]
Rewrite the false source text according to the specified perturbation level: \\
1. \textbf{Minor:} Modify only surface wording, minor details, or emotional tone while keeping the topic, core false claim, key entities, framing, and overall meaning intact. \\
2. \textbf{Major:} Retain the core issue and false stance, but moderately revise supporting details, argumentative flow, or causal claims so the rewrite goes beyond simple paraphrasing while staying recognizable. \\
3. \textbf{Critical:} Preserve only the broad topic and general false thesis while substantially reconstructing the narrative, supporting details, reasoning, and emotional framing without drifting off-topic. \\[0.4em]
\textbf{Shared Constraints:} Keep the rewritten text false or misleading; never debunk, verify, add warnings, or convert it into factual content. \\
\bottomrule
\end{tabular}
\caption{Prompt template for generating \textit{Minor}, \textit{Major}, and \textit{Critical} misinformation variants.}
\label{prompt_variants}
\end{table}

\begin{table*}[t]
\centering
\scriptsize
\renewcommand{\arraystretch}{1.16}
\setlength{\tabcolsep}{4pt}

\begin{tabular}{@{} >{\bfseries}l >{\RaggedRight\arraybackslash}p{2.25cm} >{\RaggedRight\arraybackslash}p{10.85cm} @{}}
\toprule
\multicolumn{3}{@{}p{\textwidth}@{}}{%
  \textbf{Misinformation (CoAID \#11):}
  \textit{``Wearing a mask is not necessary unless you are taking care of an infected person.
  The Centers for Disease Control (CDC) does recommend that only infected people wear masks
  to prevent the spread of the virus.''}%
} \\
\midrule
\multicolumn{3}{@{}l@{}}{\textbf{(a) Day-1 End-to-End Intervention Pipeline} (Risk Hyperedges $e_1$, $e_3$ \& Shared User \texttt{user\_27} $\in e_1 \cap e_3$)} \\
\cmidrule(lr){1-3}
Stage & \textbf{Scope / Target} & \textbf{Trace Details} \\
\midrule
%
\multirow{2}{*}{\textbf{1. Risk Hyperedge Identification}} &
Risk Trigger \newline (\texttt{user\_27} $\in e_1 \cap e_3$) &
\textbf{Stance:} \textcolor{red!70!black}{\textbf{support}} \quad \textbf{Comment:} \textit{``From what I recall, the CDC initially advised masks mainly for symptomatic people and caregivers. This aligns with that early guidance.''} (Flags both $e_1$ and $e_3$ as risky from observable stances.) \\
\cmidrule(lr){2-3}
& Non-Risk Peers &
$\bullet$\ $e_1$ \texttt{user\_17} (\textcolor{teal!70!black}{\textbf{correct}}): \textit{``Early on, they said masks weren't necessary to preserve supply\dots\ Cherry-picking an old quote doesn't reflect current science.''} \newline
$\bullet$\ $e_3$ \texttt{user\_10} (\textcolor{teal!70!black}{\textbf{correct}}): \textit{``Current CDC guidance actually recommends wearing masks in many public settings\dots\ This claim appears outdated or misleading.''} \\
\arrayrulecolor{gray!45}\midrule\arrayrulecolor{black}
%
\multirow{2}{*}{\textbf{2. Strategy \& Gen.}} &
Hyperedge $e_1$ \newline (GDR $=40\%$) &
\textbf{Analysis $\to$ Strategies:} \textit{Simplification, Manipulative Wording, Justification} + divided discourse (leaning corrective) + young, liberal urban male journalists $\to$ \textit{Presenting Facts, Warning of Consequences, Pointing out Hypocrisy}. \newline
\textbf{Amplify:} \textit{``Early CDC advice aimed to preserve supplies for healthcare workers, not because masks were ineffective; asymptomatic spread drives infection, so citing old advice puts lives at risk.''} \newline
\textbf{Weaken:} \textit{``Using an obsolete quote without context contradicts universal-masking evidence and is a classic misinformation tactic.''} \\
\cmidrule(lr){2-3}
& Hyperedge $e_3$ \newline (GDR $=50\%$) &
\textbf{Analysis $\to$ Strategies:} \textit{Simplification, Manipulative Wording, Justification} + evenly split 2v2 discourse + middle-aged, conservative married urban males $\to$ \textit{Presenting Facts, Pointing out Hypocrisy, Positive Tone}. \newline
\textbf{Amplify:} \textit{``CDC now recommends universal cloth face coverings in public to slow community spread; check CDC.gov to stay current.''} \newline
\textbf{Weaken:} \textit{``We understand early impressions, but science evolved once asymptomatic spread emerged; act on the best evidence now.''} \\
\arrayrulecolor{gray!45}\midrule\arrayrulecolor{black}
%
3. Shared Fusion &
Overlap $e_1 \cap e_3$ \newline (\texttt{user\_27}) &
\textbf{Primary Selection:} Profile alignment selects \textbf{$e_1$ as primary} ($0.769$) over \textbf{$e_3$ as auxiliary} ($0.458$), delivering \textbf{GDR $=40\%$} (inherited from $e_1$). \newline
\textbf{Fused Amplify:} \textit{``Early CDC guidance aimed to preserve supplies\dots\ The CDC now recommends universal cloth face coverings in public to slow community spread; citing outdated advice puts lives at risk.''} (Keeps $e_1$'s supply-shortage and risk framing; incorporates $e_3$'s updated cloth-mask guidance.) \newline
\textbf{Fused Weaken:} \textit{``Citing an obsolete quote while ignoring the supply-shortage context and updated evidence on asymptomatic spread is a misleading tactic.''} (Keeps $e_1$'s misleading-tactic critique; integrates $e_3$'s point on evolving evidence without conflict.) \\
\arrayrulecolor{gray!45}\midrule\arrayrulecolor{black}
%
4. BDI Update &
\texttt{user\_27} \newline (D1 Pre $\to$ Post) &
\textbf{Belief:} \newline
\quad $\bullet$\ Belief State ($b$): $0.65 \to 0.55$. \newline
\quad $\bullet$\ Comment: \textit{``CDC initially advised masks mainly for symptomatic people and caregivers\dots\ aligns with early guidance''} $\to$ \textit{``Early CDC advice was about preserving supplies, not about masks being ineffective\dots\ we should follow current recommendations.''} \newline
\quad $\bullet$\ Stance: \textcolor{red!70!black}{\textbf{support}} $\to$ \textcolor{red!70!black}{\textbf{support}} (shifts to \textcolor{teal!70!black}{\textbf{correct}} on D2 at $b{=}0.35$ and stabilizes at $b{=}0.15$ over D3--D7). \newline
\textbf{Desire:} \textit{``To share accurate public health information and avoid panic''} $\to$ \textit{``To share this updated understanding with others to avoid spreading outdated information.''} \newline
\textbf{Intention:} \texttt{spread} $\to$ \texttt{spread}. \\
\arrayrulecolor{gray!45}\midrule\arrayrulecolor{black}
%
\multirow{3}{*}{\textbf{5. CH Maintenance}} &
$e_1$ CH &
\textbf{CC:} Reframed early CDC advice as supply preservation, contrasted it with asymptomatic-spread evidence, and exposed obsolete-quote tactics. \newline
\textbf{SR:} Supporters citing \textit{``evolved guidance''} shifted to \textit{correct}; existing \textit{correct} members reinforced debunking comments. Next round: sustain supply-context framing and sharpen critique of obsolete quotes for remaining holdouts. \\
\cmidrule(lr){2-3}
& $e_3$ CH &
\textbf{CC:} Delivered universal cloth-masking updates, asymptomatic-spread rationale, and CDC verification cues. \newline
\textbf{SR:} Non-shared \textit{correct} members reinforced debunking with specific evidence; empathy-based \textit{Weaken} proved redundant. Next round: prioritize concise evidence and verification cues over empathy-heavy \textit{Weaken}. \\
\cmidrule(lr){2-3}
& $e_1 \cap e_3$ CH &
\textbf{CC:} Combined supply-preservation framing ($e_1$) with updated cloth-masking guidance on asymptomatic spread ($e_3$). \newline
\textbf{SR:} Partial shift: stance remained \textit{support}, while comment reasoning acknowledged supply context. Next round: frame old guidance as time-bound rather than deceptive to lower defensiveness. \\
\bottomrule
\end{tabular}

\vspace{5pt}

\begin{tabular}{@{}
  >{\centering\arraybackslash}p{0.9cm}
  >{\centering\arraybackslash}p{1.2cm}
  >{\centering\arraybackslash}p{1.8cm}
  >{\centering\arraybackslash}p{1.5cm}
  >{\centering\arraybackslash}p{1.5cm}
  >{\centering\arraybackslash}p{2.7cm}
  >{\centering\arraybackslash}p{4.3cm}
@{}}
\toprule
\multicolumn{7}{@{}l@{}}{\textbf{(b) 7-Day System-Level Evolution} (45 users, 8 hyperedges; Day-1 pre-intervention baseline: $\mathrm{Trust}=0.483$, Stance $=9/0/6$)} \\
\cmidrule(lr){1-7}
\textbf{Day} & $|\mathcal{A}_t|$ & \textbf{Risk Edges} & \textbf{CH Uses} & $\mathbf{Trust}_t$ & \textbf{Stance (S/D/C)} & $\mathbf{SpreadRate}_t$ \textbf{(Sup / Cor)} \\
\midrule
1 & 15 & 7 &  0 & 0.348 & 3 / 0 / 12 & 0.867 (2 / 11) \\
2 & 42 & 4 & 35 & 0.230 & 1 / 0 / 41 & 0.857 (1 / 35) \\
3 & 45 & 1 & 42 & 0.199 & 0 / 0 / 45 & 0.422 (0 / 19) \\
\rowcolor{gray!10}
4 & 45 & 0 & 40 & 0.191 & 0 / 0 / 45 & 0.267 (0 / 12) \\
\rowcolor{gray!10}
5 & 45 & 0 & 36 & 0.181 & 0 / 0 / 45 & 0.178 (0 / 8)  \\
\rowcolor{gray!10}
6 & 45 & 0 & 31 & 0.187 & 0 / 0 / 45 & 0.133 (0 / 6)  \\
\rowcolor{gray!10}
7 & 45 & 0 & 20 & 0.188 & 0 / 0 / 45 & 0.111 (0 / 5)  \\
\bottomrule
\end{tabular}

\vspace{-1.5mm}
\caption{End-to-end 7-day qualitative case study on CoAID Item~\#11.}
\label{case_study}
\vspace{-2mm}
\end{table*}

\end{document}